%% file: main.tex
\documentclass[11pt,a4paper]{article}
\PassOptionsToPackage{table}{xcolor}
\usepackage[preprint]{acl}
\usepackage[T1]{fontenc}
\usepackage[utf8]{inputenc}
\usepackage{times}
\usepackage{latexsym}
\usepackage{amsmath,amssymb}
\usepackage{graphicx}
\usepackage{booktabs}
\usepackage{multirow}
\usepackage{xcolor}
\usepackage{enumitem}
\usepackage{placeins}
\extrafloats{100}

\renewcommand{\topfraction}{0.7}
\renewcommand{\bottomfraction}{0.45}
\renewcommand{\dbltopfraction}{0.7}
\renewcommand{\textfraction}{0.2}
\renewcommand{\floatpagefraction}{0.7}
\renewcommand{\dblfloatpagefraction}{0.7}

\definecolor{firstbest}{RGB}{0,110,110}    
\definecolor{secondbest}{RGB}{168,25,60}   

\newcommand{\ns}[1]{\textcolor{gray}{#1}}

\title{Large Decision Model as Recommender System: A Diagnostic Perspective}

\author{
  \textbf{Sheldon Yu\textsuperscript{1}},
  \textbf{Junda Wu\textsuperscript{2}},
  \textbf{Hanling Wang\textsuperscript{1}},
  \textbf{Zhouhang Xie\textsuperscript{1}},
  \textbf{Zhendong Chu\textsuperscript{3}},
\\
  \textbf{Zhenwei Tang\textsuperscript{4}},
  \textbf{Sizhe Zhou\textsuperscript{6}},
  \textbf{Qianqian Tong\textsuperscript{5}},
  \textbf{Sungchul Kim\textsuperscript{2}},
\\
  \textbf{Julian McAuley\textsuperscript{1}},
  \textbf{Jiawei Han\textsuperscript{6}},
  \textbf{Tong Yu\textsuperscript{2}}\thanks{Corresponding author.}
\\
  \textsuperscript{1}UC San Diego \quad
  \textsuperscript{2}Adobe Research \quad
  \textsuperscript{3}University of Virginia \quad
  \textsuperscript{4}University of Toronto
\\
  \textsuperscript{5}University of North Carolina at Greensboro \quad
  \textsuperscript{6}University of Illinois at Urbana-Champaign
\\
  \small\texttt{\{ziy040,haw168,zhx022,jmcauley\}@ucsd.edu} \quad \texttt{\{jundaw,sukim,tyu\}@adobe.com}
\\
  \small\texttt{zc9uy@virginia.edu} \quad \texttt{josephtang@cs.toronto.edu} \quad \texttt{q\_tong@uncg.edu}
\\
  \small\texttt{\{sizhez,hanj\}@illinois.edu}
}

\begin{document}
\maketitle
\addtocontents{toc}{\protect\setcounter{tocdepth}{-1}}
\input{contents/1_abs}
\input{contents/2_intro}
\input{contents/4_method}
\input{contents/5_exp}
\FloatBarrier
\input{contents/7_conclusion}

\input{contents/9_limitations}
\bibliography{main}
\appendix
\renewcommand{\contentsname}{Appendix}
\renewcommand{\thesubsection}{A.\arabic{subsection}}
\flushbottom
\setlength{\intextsep}{8pt plus 4pt minus 2pt}
\setcounter{topnumber}{3}\setcounter{bottomnumber}{2}\setcounter{totalnumber}{5}\setcounter{dbltopnumber}{3}
\renewcommand{\topfraction}{0.95}\renewcommand{\bottomfraction}{0.6}\renewcommand{\dbltopfraction}{0.95}
\renewcommand{\textfraction}{0.05}\renewcommand{\floatpagefraction}{0.8}\renewcommand{\dblfloatpagefraction}{0.8}
\addtocontents{toc}{\protect\setcounter{tocdepth}{3}}
\twocolumn[\begin{@twocolumnfalse}\tableofcontents\vspace{1.5em}\end{@twocolumnfalse}]
\input{contents/8_appendix}
\end{document}

%% file: contents/1_abs.tex
\begin{abstract}
Large Decision Models such as Jev have drawn wide attention for making choices: given a situation and a question, they return a probability for every allowed answer.
This makes them natural rankers for recommender systems, but in practical recommendation pipelines, the choice of decision interface and input context can affect both ranking reliability and inference efficiency.
We diagnose three Large Decision Models as zero-shot recommenders in sequential, conversational, and generative recommendation, comparing three ways of asking them against trained recommenders, text retrievers, and LLM prompting.
Diagnostic experiments then vary item popularity, candidate order, context, item titles, and stated dislikes.
On all three dialogue datasets, all three models outperform baselines,
and they are fast because they read answer probabilities instead of generating text.
They also break in clear ways: they rely on titles they already know, listwise choice favors the first candidate, and stated dislikes are recognized but only partly obeyed.
Large Decision Models can already recommend and we show where to trust them and where not to.
\end{abstract}

%% file: contents/2_intro.tex
\section{Introduction}
\label{sec:intro}

Large Decision Models such as Jev~\cite{typesafe2026jev} are a new class of models built for fast, structured decisions: given a natural-language state and a question with a fixed set of allowed answers, they return a probability for every answer in a single query, without generating text.

Large language models (LLMs) can read any text and answer any question, but they generate answers token by token~\cite{lu2024multicandidate}, often after long reasoning~\cite{yu2025explainable,yu2026loops} that is slow and costly~\cite{chen2024overthinking,cheng2026stars,mundada2026wsgrpo} and adds little accuracy outside math and logic~\cite{sprague2025cot}.
Traditional classifiers are fast and return probabilities~\citep[e.g.,][]{yu2026fraud}, but they rely on fixed features and labels and cannot read a free-form description or answer a new question without retraining.
Large Decision Models fill this gap: they read natural language like an LLM and answer in one fast query like a classifier.

Recommendation fits this shape, with the user's history or conversation as the state and the candidate items as the answers.
LLM recommenders are well studied~\cite{geng2022p5,hou2024llmrank,bao2023tallrec,he2023zeroshotcrs,wu2024coral} and known to mishandle history order and to be biased by popularity and candidate position~\cite{hou2024llmrank,lichtenberg2024popularity}.
Using a Large Decision Model as a ranker requires understanding what it relies on and where it fails, 
for instance, whether to score candidates jointly or separately~\citep[cf.][]{yu2026agent2ucb}, how much user history to retain, and when to preserve a generator's ranking instead of reranking it~\citep[cf.][]{surana2026fgrpo}.

We diagnose three Large Decision Models (JevK5, Winnow-E4B, and OpenJev) as zero-shot recommenders in sequential, conversational, and generative recommendation, where they choose among items proposed by TIGER~\cite{rajput2023tiger}.
We ask each model through one listwise question over all candidates (Choice), a yes/no question per candidate (Noul), or a five-level score per candidate (Score), compare them with trained sequential recommenders~\cite{kang2018sasrec,sun2019bert4rec}, text retrievers, and a prompted LLM~\cite{hou2024llmrank}, and run diagnostic experiments on JevK5 that change one part of the input at a time.
We find that (1) on all three dialogue datasets, all three models beat every baseline (OpenJev: 74.2 vs.\ 63.9 NDCG@10 on ReDial), while trained recommenders stay well ahead on interaction logs;
(2) JevK5 relies heavily on known titles, as hiding them lowers NDCG@5 on MovieLens-1M from 45.3 to 29.9;
(3) Choice ranks the first-listed candidate first up to 19\% of the time against 5\% by chance, and JevK5 weighs the oldest history items most, so reversing the history helps it;
(4) raw context beats an LLM-written summary by 7 to 9 NDCG@5 points;
(5) JevK5 recognizes a stated dislike almost perfectly (AUC 0.96), yet unwanted items still fill 23\% of its top five; and
(6) a generator's own order beats re-ranking by the decision model unless a short code prefix leaves a large group of similar items.
\textbf{Contributions}:
\begin{itemize}[leftmargin=*,nosep]
    \item A diagnostic study of Large Decision Models as recommenders in sequential, conversational, and generative settings.
    \item A comparison of three Large Decision Models with trained, text-based, and LLM baselines on five datasets and two cross-domain pairs.
    \item Findings on what these models rely on and where they fail, with practical guidance for using them as rankers.
\end{itemize}

%% file: contents/4_method.tex
\section{Decision Models as Recommendation Rankers}
\label{sec:method}

\subsection{Ranking with Decision Queries}
\label{sec:ranking}

A Large Decision Model answers a query made of a natural-language state $x$, a question $q$, and a finite set of allowed answers $\mathcal{A}$~\citep[cf.][]{yu2026olivia} by returning a distribution $p_\theta(a \mid x, q, \mathcal{A})$ over $\mathcal{A}$, so no output text has to be parsed.
A recommendation instance pairs a state $x$ with an ordered candidate list $C = (c_1, \ldots, c_m)$ from the catalog $\mathcal{I}$ that contains one target $c^\star$, each item $i$ being shown through its text $\tau(i)$, such as its title.
A ranker scores and sorts the candidates (ties broken at random), and we report Hit@$k$ and NDCG@$k$ of the target, averaged over instances; unlike an LLM ranker, which writes the order as text, a Large Decision Model reads the scores from answer probabilities.

\subsection{Decision Interfaces}
\label{sec:interfaces}

Choice asks one question $q_{\mathrm{C}}(C)$ that lists all candidates and takes their positions $\{1, \ldots, m\}$ as answers, Noul asks a yes/no question $q_{\mathrm{N}}(c_j)$ about each candidate, and Score asks a question $q_{\mathrm{S}}(c_j)$ about each candidate with five ordered answers $\{1, \ldots, 5\}$, from very unlikely to very likely.
Leaving the answer sets implicit, the scores are
\begin{align}
    s_j^{\mathrm{Choice}} &= p_\theta\big(j \mid x, q_{\mathrm{C}}(C)\big), \nonumber \\
    s_j^{\mathrm{Noul}} &= p_\theta\big(\text{yes} \mid x, q_{\mathrm{N}}(c_j)\big), \label{eq:interfaces} \\
    s_j^{\mathrm{Score}} &= \textstyle\sum_{r=1}^{5} r \, p_\theta\big(r \mid x, q_{\mathrm{S}}(c_j)\big). \nonumber
\end{align}
Choice needs one query per instance and Noul and Score need $m$; because Noul and Score see one candidate per question, reordering $C$ leaves their scores unchanged, so position bias can arise only under Choice.

\subsection{Recommendation Settings}
\label{sec:settings}

Let $\rho(\cdot)$ render user data as text, and let the target and a set of negatives $\mathcal{N}$ be arranged in a random order.
In \emph{sequential} recommendation, a user's history $H_u = (h_1, \ldots, h_T)$ gives the target $c^\star = h_T$ and the state $x = \rho(h_{T-L}, \ldots, h_{T-1})$, with $\mathcal{N} \subseteq \mathcal{I} \setminus H_u$; in the cross-domain variant, history and candidates come from different catalogs~\citep[cf.][]{wu2022dynamics}.
In \emph{conversational} recommendation, the state is the dialogue so far, $x = \rho(d_1, \ldots, d_n)$, mixing language with item mentions, and each item recommended in the next system turn is one instance.

In \emph{generative} recommendation~\cite{huang2025fm4recsys}, a generator such as TIGER~\cite{rajput2023tiger} gives each item a semantic ID $z(i) = (z_1(i), \ldots, z_K(i))$, learned from item text so that similar items share leading codes, and generates the next item's ID code by code with $p_\phi(z \mid H_u)$.
The decision model can take over after the first $\ell$ codes, choosing among the $m$ highest-scoring items under the decoded prefix $\hat{z}_{1:\ell}$,
\begin{equation}
    B_\ell = \{\, i \in \mathcal{I} : z_{1:\ell}(i) = \hat{z}_{1:\ell} \,\} ,
    \label{eq:prefix}
\end{equation}
or re-rank the generator's $m$ best items; the negatives are then items the generator finds likely, a missing target scores zero, and the reference is the generator's own order.

\subsection{Diagnostic Experiments}
\label{sec:diagnostic}

A diagnostic experiment changes the state, the candidates, or the item text by $g$ and keeps everything else fixed~\citep[cf.][]{qiu2026latent,yu2026hindsight}; since the model is frozen, the effect on a metric $M$ over the instances $\mathcal{S}$ is the paired difference
\begin{equation}
    \Delta_M(g) = \frac{1}{|\mathcal{S}|} \sum_{i \in \mathcal{S}} \Big( M_i^{\,g} - M_i \Big) ,
    \label{eq:delta}
\end{equation}
where $M_i$ and $M_i^{\,g}$ are the metric on instance $i$ before and after the change.

%% file: contents/5_exp.tex
\section{Experimental Setup}
\label{sec:exp}
\label{sec:exp_setup}

This section gives the shared setup; Sections~\ref{sec:exp_seq}--\ref{sec:exp_gen} report the results, and Appendices~\ref{sec:app_seq}--\ref{sec:app_gen} list exact values for every experiment.
\input{contents/tables/exp_main}

\textbf{Models.}
We evaluate JevK5 (4B parameters, bfloat16), Winnow-E4B (Gemma~4 E4B, 4.5B effective parameters, 8-bit), and OpenJev (27B, FP8;~\citealp{openjev2026})\footnote{We used OpenJev v1 (\href{https://huggingface.co/openjev/openjev}{\texttt{openjev/openjev}}). The OpenJev project released these weights under the \href{https://creativecommons.org/licenses/by-nc/4.0/}{\mbox{CC BY-NC 4.0}} license.} with the same states and question wording; the diagnostic experiments use JevK5, which matches the size of the prompted LLM baseline.

\textbf{Datasets.}
Sequential recommendation uses MovieLens-1M~\cite{harper2015movielens} and Amazon Movies \& TV (2018, 5-core)~\cite{ni2019justifying}, where we evaluate 11,332 users (10,000 sampled plus 1,332 needed by the long-history subsets); cross-domain recommendation pairs Amazon Books with Movies \& TV (near) and CDs \& Vinyl (far), using 2,000 users active in both domains.
Conversational recommendation uses ReDial~\cite{li2018redial}, Reddit-Movie~\cite{he2023zeroshotcrs} (4,000 of 19,630 test instances), and INSPIRED~\cite{hayati2020inspired}; Tables~\ref{tab:exp_datasets_seq} and~\ref{tab:exp_datasets_conv} list all sizes, and items are shown by title.

\textbf{Protocol.}
For interaction data, each user's last item is the target, the one before it is for validation, and the state holds the 50 most recent earlier items; for dialogues, the state holds all turns before a recommendation turn, and each recommended movie is one instance.
Each list holds the target and 19 negatives sampled uniformly from items the user has not interacted with (the whole catalog for dialogues), in random order, and is sampled once and shared by all methods.

\textbf{Baselines.}
Pop, SASRec~\cite{kang2018sasrec}, and BERT4Rec~\cite{sun2019bert4rec} are trained with RecBole~\cite{zhao2021recbole} and the hyperparameters of \citet{hou2024llmrank}, on mentioned-movie sequences for dialogues.
BM25~\cite{robertson2009bm25} and bge-base~\cite{xiao2024cpack} rank by text similarity without making a decision, and Qwen3.5-4B prompting follows \citet{hou2024llmrank} (greedy decoding, thinking disabled, at most 4,096 new tokens, missing candidates appended at random).

\textbf{Metrics.}
We report NDCG@$K$ and Hit@$K$ for $K \in \{1, 5, 10, 20\}$ (a random order gives 22.7 NDCG@10), multiplied by 100; diagnostic experiments report NDCG@5 and the paired difference of Eq.~\ref{eq:delta} with a 95\% bootstrap interval over 1,000 resamples, significant when it excludes zero.

\textbf{Speed measurement.}
We time one full ranking of 20 candidates, one request at a time, on 200 instances each of ML-1M and ReDial after 10 warm-up instances, with each system on its own A100 GPU; JevK5 runs in plain PyTorch and the prompted LLM in the optimized vLLM engine, so the comparison does not favor JevK5.

\section{Sequential Recommendation}
\label{sec:exp_seq}

\begin{figure}[t]
\centering
\includegraphics[width=\columnwidth]{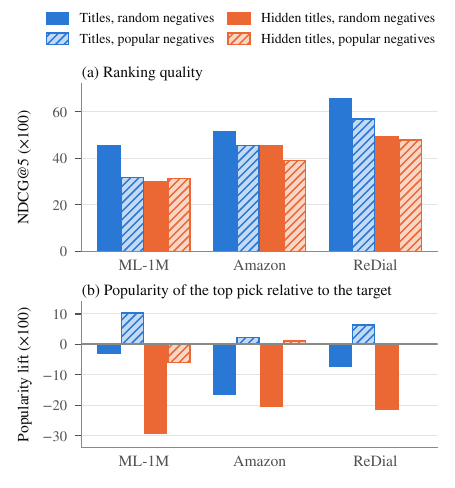}
\caption{Popularity and hidden titles (JevK5 Score). (a) NDCG@5. (b) Popularity lift: popularity percentile of the top pick minus that of the target.}
\label{fig:exp_pop_titles}
\vspace{-1em}
\end{figure}

\subsection{Overall Performance and Transfer}

Trained sequential models lead on interaction logs (Table~\ref{tab:exp_main}): SASRec and BERT4Rec reach 81.0 and 81.9 NDCG@10 on ML-1M, against 60.3 for OpenJev, the best Large Decision Model.
All three Large Decision Models beat Qwen3.5-4B prompting and both text retrievers at NDCG@5, @10, and @20.
Popularity is also strong because uniform negatives are mostly obscure: Pop beats JevK5 and Winnow-E4B and edges out OpenJev on Amazon (62.9 vs.\ 62.3).
The best interface depends on the model (Table~\ref{tab:exp_interfaces_seq}): JevK5 prefers the per-candidate interfaces (51.4--51.8 vs.\ 41.3 for Choice on ML-1M), whereas OpenJev prefers Choice (66.9 vs.\ 60.3).
Across domains, from an Amazon Books history to Movies \& TV or CDs \& Vinyl candidates, JevK5 beats Qwen3.5-4B in three of four settings (Appendix~\ref{sec:app_cross}).

\subsection{What JevK5 Relies On}

We first sample the negatives in proportion to popularity$^{0.75}$, or hide titles behind an anonymous ID and a short description (genres and year on ML-1M; category and description on Amazon).
Popular negatives lower JevK5's NDCG@5 by 13.5 on ML-1M and 5.8 on Amazon (Figure~\ref{fig:exp_pop_titles}a), and hiding titles costs about as much (15.4 and 6.0), so JevK5 relies heavily on titles it already knows.
It does not favor popular items: its top pick is about as popular as the target on ML-1M (lift $-$2.9), less popular on Amazon ($-$16.4), and even less so with hidden titles ($-$29.3 and $-$20.5).

The raw history also beats a summary of it~\citep[cf.][]{zhou2026filesystem}: a Qwen3.5-4B profile of at most 100 words (liked and disliked genres, recent tendency) lowers NDCG@5 from 45.3 to 36.2 (Table~\ref{tab:exp_seq_profile}), and adding the 10 most recent items recovers only 1.2 points.
Explaining Choice's picks with three yes/no statements per candidate shows that similarity to recent items drives them most, genre match second, and popularity least (Appendix~\ref{sec:app_explain}).

\subsection{Order and Length of the Input}
\label{sec:exp_seq_order}

Only Choice can depend on candidate order (Section~\ref{sec:interfaces}); we measure how often it ranks the first-listed candidate first, move the target to fixed positions, and compare 10 random orders of the same list.
\begin{figure}[ht]
\centering
\includegraphics[width=\columnwidth]{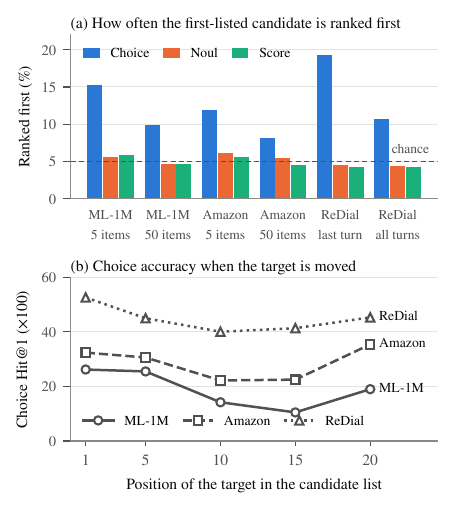}
\caption{Candidate position bias of JevK5. (a) How often the first-listed candidate is ranked first (chance: 5\%). (b) Choice Hit@1 by target position.}
\label{fig:exp_position}
\vspace{-1em}
\end{figure}
Choice ranks the first-listed candidate first in 15.3\% of ML-1M lists with 5 history items (9.9\% with 50), against 5\% by chance, while Noul and Score stay at chance (Figure~\ref{fig:exp_position}a).
Its Hit@1 falls from 26.2 with the target first to 10.5 at position 15 and recovers to 19.0 at position 20, and reordering changes its distribution substantially (symmetric KL 0.41).
Within the history, moving the item most similar to the target (by bge-base embeddings) to the oldest position helps most (+8.1 NDCG@5 on ML-1M, +3.0 on Amazon; Table~\ref{tab:exp_seq_recency}), the middle has no effect, and the newest helps little (+1.1): JevK5 weighs the start of its input, here the oldest items, most.
We shuffle part of the history, reverse it, or replace part of it with random items, comparing with SASRec, BM25, and Qwen3.5-4B prompting.
\begin{figure}[ht]
\centering
\includegraphics[width=\columnwidth]{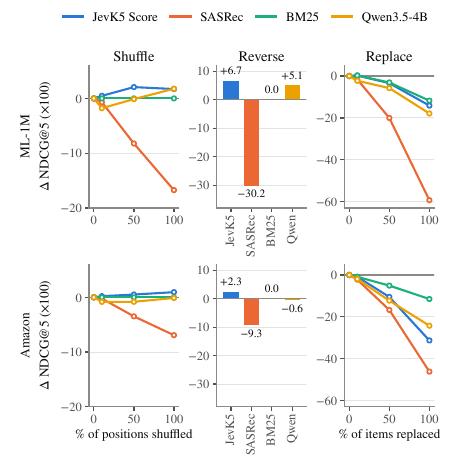}
\caption{Change in NDCG@5 when the 50-item history is shuffled, reversed, or partly replaced by random items.}
\label{fig:exp_history_order}
\end{figure}
Reversal, which moves the most recent items to the start, helps JevK5 (+6.7 NDCG@5 on ML-1M, +2.3 on Amazon; Figure~\ref{fig:exp_history_order}) and Qwen3.5-4B on ML-1M (+5.1), whereas SASRec loses 30.2 and 9.3; shuffling does not hurt JevK5.
Replacing all 50 items costs JevK5 14.1 and 31.3 points and SASRec 59.3 and 46.1.

For history length, we keep the $k$ most recent items ($k = 5$ to 50 for users with $\geq$50 interactions, 50 to 200 for users with $\geq$200).
Figure~\ref{fig:exp_context_length}a), whereas on Amazon it needs at least 20 items (44.8 at $k = 5$ vs.\ 50.3 at $k = 50$); it does not improve beyond 50 items, and SASRec, which needs 10 to 20 items, stays far ahead at every length.

\section{Conversational Recommendation}
\label{sec:exp_conv}

\subsection{Overall Performance and Efficiency}
\label{sec:exp_efficiency}

On dialogues, all three Large Decision Models beat every baseline at NDCG@5, @10, and @20 (Table~\ref{tab:exp_main}); OpenJev reaches 74.2, 69.6, and 69.8 NDCG@10 on ReDial, Reddit-Movie, and INSPIRED, against 63.9, 59.0, and 59.3 for the best baseline.
The only exception is JevK5 at NDCG@1 on Reddit-Movie (39.2 vs.\ 39.6 for Qwen3.5-4B); trained recommenders fall behind because they see only the mentioned movies, not the words.
The interfaces differ by at most 2.8 NDCG@10 for JevK5 and Winnow-E4B, while OpenJev prefers Choice on Reddit-Movie and INSPIRED (Table~\ref{tab:exp_interfaces_conv}).

\begin{figure}[t]
\centering
\includegraphics[width=\columnwidth]{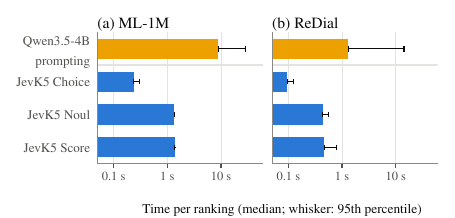}
\caption{Time to rank 20 candidates, one request at a time (log scale; bar: median, whisker: 95th percentile).}
\label{fig:exp_speed}
\end{figure}

The models are also fast: with Choice, they rank 20 candidates in under 0.4 seconds on ML-1M, 23 to 48 times faster than Qwen3.5-4B prompting (median 8.9 seconds), which writes about 1,450 tokens
per ranking (Figure~\ref{fig:exp_speed}; Table~\ref{tab:exp_speed}).
Noul and Score ask 20 questions: JevK5 Score is still faster than prompting (1.4 and 0.46 seconds on ML-1M and ReDial), but OpenJev Score matches its 1.3-second median on ReDial, where prompting writes about 430 tokens yet varies widely (95th percentile 14.3 seconds).
Trained and text-only rankers stay far cheaper (under 12 milliseconds).
\begin{figure}[t]
\centering
\includegraphics[width=\columnwidth]{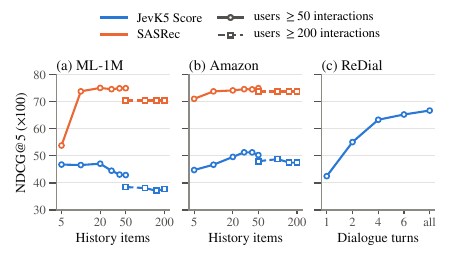}
\caption{NDCG@5 against the number of most recent history items (a, b; dashed: users with $\geq$200 interactions) and dialogue turns (c).}
\label{fig:exp_context_length}
\end{figure}
\subsection{What JevK5 Relies On}
\label{sec:exp_conv_relies}

On ReDial, with popularity counted as mentions in training dialogues and titles replaced by Qwen3.5-4B descriptions, the sequential pattern repeats (Figure~\ref{fig:exp_pop_titles}): popular negatives cost 8.7 NDCG@5, hidden titles 16.3, and the top pick becomes much less popular than the target (lift $-$21.4).
Part of the hidden-title loss may stem from the descriptions, whose plots of obscure films are often invented.
A Qwen3.5-4B summary of at most 100 words (wants, does not want, movies mentioned) lowers NDCG@5 from 65.6 to 58.3 (Table~\ref{tab:exp_conv_summary}), and adding the last two turns recovers only 0.8.

In dialogue, similarity to the mentioned movies dominates the pick (Appendix~\ref{sec:app_explain}).
Consistently, on dialogues whose mentions can all be located, replacing the mentions with random movies costs 13.1 NDCG@5 and removing them 10.3, whereas keeping only the mentions costs 4.6 and swapping them has no significant effect (Table~\ref{tab:exp_conv_mentions}): the movie names carry most of the signal.

\subsection{Position, Length, and Stated Dislikes}
\label{sec:exp_conv_position}

Choice again over-selects the first candidate (Figure~\ref{fig:exp_position}a), in 19.3\% of lists with only the last turn and 10.6\% with the full dialogue, against 5\% by chance; its Hit@1 drops from 52.6 with the target first to 40.1 at position 10 (symmetric KL under reordering 0.34).
On dialogues with at least six turns before the recommendation, keeping only the last 1, 2, 4, or 6 turns always hurts (Figure~\ref{fig:exp_context_length}c): NDCG@5 rises from 42.5 with one turn to 63.3 with four and 66.7 with all, flattening after about four turns.

For stated dislikes, Qwen3.5-4B adds one sentence to the last user turn of 440 ReDial dialogues that rejects either one of the target's genres (105 dialogues) or another mentioned movie (335), and five candidates matching the dislike join each list.
JevK5 recognizes the dislike when asked directly: the Noul probability that the user does not want X rises from 46.6\% to 86.4\% (AUC 0.963; Table~\ref{tab:exp_conv_negation}).
Yet unwanted items still fill 22.8\% of its top five (34.7\% without the sentence, 20\% for a random order), and 69.1\% of dialogues keep at least one; genre dislikes are followed better (24.4\% to 12.6\%) than movie dislikes (38.0\% to 26.0\%).
Since the genre dislike names one of the target's own genres, the target's lower NDCG@5 (54.5 to 24.8) is the expected response.

\section{Generative Recommendation}
\label{sec:exp_gen}
We train TIGER~\cite{rajput2023tiger} on ML-1M and Amazon with Sentence-T5~\cite{ni2021sentencet5} embeddings, a residual quantizer with three 256-value codes plus a collision code, and a small encoder--decoder, using Adam with dead-code restarts because the original Adagrad setting collapsed most items onto few codes.
It reaches full-catalog Recall@10 of 22.9 and 13.5 (Table~\ref{tab:exp_gen_tiger}) and nearly matches SASRec on the main benchmark (80.1 vs.\ 81.0 NDCG@10 on ML-1M).

TIGER then decodes $\ell \in \{1, 2, 3\}$ codes, and JevK5 Choice ranks the (at most 20) items under that prefix (Eq.~\ref{eq:prefix}); as a reference, it also re-ranks SASRec's top 20.
\begin{figure}[t]
\centering
\includegraphics[width=\columnwidth]{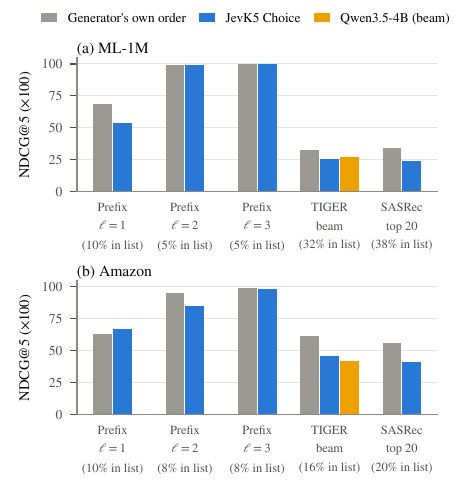}
\caption{NDCG@5 of the generator's own order vs.\ JevK5 Choice (and Qwen3.5-4B on the beam) on the same candidates, for users whose target is in the list.}
\label{fig:exp_generative}
\end{figure}
Only 5 to 10\% of targets fall inside the list (Figure~\ref{fig:exp_generative}), and at depths 2 and 3 the groups hold one to six items, leaving little to decide.
At depth 1, JevK5 loses to TIGER's order on ML-1M ($-$15.2 NDCG@5) but wins on Amazon (+3.5), where a group holds about 275 similar items; on SASRec's top 20 it loses on both datasets ($-$10.2 and $-$14.7).
Fewer than 40 cold-start or long-tail targets fall in any list, too few to analyze.
On TIGER's top-20 beam, TIGER's own order also beats JevK5 Choice (32.7 vs.\ 25.7 NDCG@5 on ML-1M and 61.3 vs.\ 45.8 on Amazon, for users whose target is in the beam), since every candidate is one the generator finds likely.
Against Qwen3.5-4B prompting the result is mixed: JevK5 is better on Amazon NDCG@5 (+3.8), Qwen3.5-4B on ML-1M Hit@1 (+4.8), and the other comparisons are not significant.

\subsection{Confidence on Hard Candidates}
We measure how well JevK5's top Choice probability separates correct from wrong picks (AUROC) and its calibration error (ECE, 10 bins), and test a gate that uses JevK5's order only when its top-two margin exceeds a threshold tuned on half of the users.
On Amazon, AUROC falls from 0.79 with random negatives to 0.65--0.74 on generator candidates and ECE rises from 0.010 to 0.066 or more (Table~\ref{tab:exp_gen_conf}); on ML-1M, confidence is weak throughout (AUROC 0.66, and 0.56 on the beam).
The gate helps only on Amazon depth-1 groups (+6.5 NDCG@5 over TIGER), where JevK5 wins.

%% file: contents/tables/exp_main.tex
\begin{table*}[t]
\centering
\footnotesize
\scriptsize
\setlength{\tabcolsep}{2.2pt}
\resizebox{\textwidth}{!}{%
\begin{tabular}{@{}cc*{20}{c}@{}}
\toprule
\multicolumn{2}{c}{\multirow{2}{*}{Method}} & \multicolumn{4}{c}{ML-1M} & \multicolumn{4}{c}{Amazon} & \multicolumn{4}{c}{ReDial} & \multicolumn{4}{c}{Reddit} & \multicolumn{4}{c}{INSPIRED} \\
\cmidrule(lr){3-6}\cmidrule(lr){7-10}\cmidrule(lr){11-14}\cmidrule(lr){15-18}\cmidrule(lr){19-22}
\multicolumn{2}{c}{} & N@1 & N@5 & N@10 & N@20 & N@1 & N@5 & N@10 & N@20 & N@1 & N@5 & N@10 & N@20 & N@1 & N@5 & N@10 & N@20 & N@1 & N@5 & N@10 & N@20 \\
\midrule
\multirow{3}{*}{\rotatebox[origin=c]{90}{trained}} & Pop & 27.5 & 49.0 & 55.6 & 58.3 & 40.9 & 58.7 & 62.9 & 66.1 & 41.1 & 60.8 & 63.9 & 67.0 & 21.0 & 38.7 & 45.1 & 51.4 & 32.9 & 45.5 & 48.1 & 56.7 \\
 & SASRec & 65.0 & 78.7 & 81.0 & 81.8 & \textbf{67.2} & \textbf{80.3} & \textbf{82.2} & \textbf{82.9} & 43.2 & 56.2 & 59.8 & 65.0 & 25.7 & 40.1 & 46.2 & 53.1 & 25.4 & 36.1 & 39.3 & 50.1 \\
 & BERT4Rec & \textbf{67.0} & \textbf{79.8} & \textbf{81.9} & \textbf{82.7} & 63.8 & 77.4 & 79.7 & 80.8 & 30.8 & 48.0 & 52.7 & 58.2 & 18.1 & 33.5 & 40.8 & 48.1 & 23.4 & 35.3 & 39.1 & 49.5 \\
\midrule
\multirow{6}{*}{\rotatebox[origin=c]{90}{zero-shot}} & BM25 & 13.0 & 26.4 & 33.8 & 43.2 & 21.6 & 31.8 & 38.0 & 47.6 & 14.6 & 24.2 & 30.9 & 42.2 & 12.6 & 22.7 & 29.6 & 40.9 & 15.9 & 29.9 & 35.2 & 44.9 \\
 & bge-base & 18.1 & 33.8 & 41.3 & 48.4 & 17.9 & 29.5 & 37.4 & 46.0 & 25.6 & 40.6 & 47.2 & 53.5 & 20.1 & 34.7 & 42.1 & 49.2 & 21.8 & 41.0 & 47.5 & 52.7 \\
 & Qwen3.5-4B & 20.3 & 36.8 & 42.2 & 50.0 & 27.1 & 41.2 & 47.0 & 53.9 & 45.6 & 60.8 & 63.9 & 68.0 & 39.6 & 54.9 & 59.0 & 63.7 & 39.3 & 54.9 & 59.3 & 63.9 \\
\cmidrule(l){2-22}
 & JevK5 & 25.3 & 45.3 & 51.4 & 55.8 & 34.0 & 51.2 & 56.8 & 60.8 & 48.1 & 65.6 & 69.1 & 71.3 & 39.2 & 55.7 & 60.9 & 64.3 & 42.5 & 60.9 & 65.2 & 67.7 \\
 & Winnow-E4B & 20.1 & 37.2 & 44.4 & 50.5 & 30.6 & 47.4 & 53.5 & 58.1 & 48.3 & 64.7 & 68.4 & 70.8 & 40.6 & 57.1 & 61.7 & 65.2 & 42.1 & 60.0 & 64.8 & 67.3 \\
 & OpenJev & 35.1 & 55.3 & 60.3 & 63.2 & 40.6 & 57.0 & 62.3 & 65.3 & \textbf{55.4} & \textbf{71.3} & \textbf{74.2} & \textbf{75.9} & \textbf{49.4} & \textbf{65.9} & \textbf{69.6} & \textbf{71.8} & \textbf{52.8} & \textbf{66.7} & \textbf{69.8} & \textbf{72.6} \\
\bottomrule
\end{tabular}}
\caption{NDCG@$K$ ($\times$100) with one target and 19 sampled negatives. Large Decision Models use Score. Bold: best per column.}
\label{tab:exp_main}
\end{table*}

%% file: contents/7_conclusion.tex
\section{Conclusion}
\label{sec:conclusion}
We diagnosed three Large Decision Models as zero-shot recommenders, with experiments spanning sequential, conversational, and generative recommendation. They generally outperform the evaluated baselines on dialogue datasets, and our analysis suggests practical guidelines: ask about each candidate separately when the order is arbitrary, favor raw history or dialogue over a summary, and generally keep the generator’s order in generative pipelines, although reranking may help when candidates are highly similar. Their Choice interface also achieves lower latency than the tested LLM prompting baseline.

%% file: contents/9_limitations.tex
\section*{Limitations}

The datasets are predominantly English-language and movie-focused, and cross-domain pairs originate from books.
Several inputs from the datasets are LLM-generated, and their quality, including possible invented plot details, may affect results.
Limited IMDb genre coverage yields only 105 genre dislikes, so that experiment is dominated by movie dislikes.
Finally, fixed wording and prompts and a single sampling seed leave sensitivity to these choices unmeasured.

%% file: contents/8_appendix.tex

\subsection{Sequential Recommendation}
\label{sec:app_seq}

\subsubsection{Datasets and Overall Performance}
MovieLens-1M holds movie ratings and Amazon Movies \& TV (2018 release, 5-core) holds product reviews; for each user, the last item in time is the target and the 50 items before it form the history.
On Amazon we evaluate 11,332 users, 10,000 drawn at random plus the 1,332 further users that the long-history subsets need, and the cross-domain pairs take the history from Amazon Books and the candidates from Movies \& TV (near) or CDs \& Vinyl (far), on 2,000 users active in both domains (Table~\ref{tab:exp_datasets_seq}).
\input{contents/tables/exp_datasets_seq}
Table~\ref{tab:exp_interfaces_seq} asks each Large Decision Model in the three ways of Section~\ref{sec:interfaces} on the same candidate lists as Table~\ref{tab:exp_main}.
The best interface depends on the model: JevK5 and Winnow-E4B do better with the per-candidate questions on ML-1M (JevK5 reaches 51.4--51.8 NDCG@10 against 41.3 with Choice), whereas OpenJev does best with Choice (66.9 against 60.3), and at NDCG@1 its Choice reaches 43.4 against 35.3 and 35.1 for Noul and Score.
On Amazon the three interfaces lie within about three points for every model; OpenJev is the strongest model under every interface, and the gap between JevK5 and Winnow-E4B is largest with the per-candidate questions on ML-1M (51.8 against 42.7 for Noul).
\input{contents/tables/exp_interfaces_seq}

\subsubsection{What JevK5 Relies On}
In Table~\ref{tab:exp_seq_pop}, the 19 negatives are sampled either uniformly or in proportion to popularity$^{0.75}$, and titles are either shown or hidden behind an anonymous ID and a short description (genres and year on ML-1M, category and description text on Amazon); the lift compares the popularity of JevK5's top pick with that of the target.
Popular negatives and hidden titles cost about the same (13.5 and 15.4 NDCG@5 on ML-1M, 5.8 and 6.0 on Amazon), and on ML-1M the two changes together are no worse than hidden titles alone (+1.4).
The lift shows no preference for popular items: with titles, the top pick is about as popular as the target on ML-1M ($-$2.9) and less popular on Amazon ($-$16.4), with hidden titles JevK5 picks clearly less popular items ($-$29.3 and $-$20.5), and the lift turns positive only when the negatives themselves are popular.
\input{contents/tables/exp_seq_pop}
For Table~\ref{tab:exp_seq_profile}, Qwen3.5-4B summarizes each user's 50 items into a profile of at most 100 words (liked genres, disliked genres, and recent tendency), which replaces the history either alone or together with the 10 most recent items.
The raw history is clearly better: the profile lowers NDCG@5 by 9.1 points, and adding the 10 most recent items recovers only 1.2 of them, so the summary loses information that JevK5 uses.
\input{contents/tables/exp_seq_profile}

\paragraph{What drives the choice.}
\label{sec:app_explain}
For Table~\ref{tab:exp_explain}, we show items as anonymous descriptions, ask three Noul statements per candidate, and fit a logistic model of which candidate Choice picks; on ML-1M the statements are that the candidate matches the history's genres, is similar to the five most recent items, and is popular, and on ReDial that it matches the stated needs, is similar to the mentioned movies, and is popular.
On ML-1M the fit is good (AUC 0.860), with similarity to recent items weighted most (10.54), genre match next (4.46), and popularity least (0.82); removing the genre field lowers Hit@1 from 14.0 to 8.2, mostly for genre-matching candidates (Spearman 0.30).
On ReDial the fit is again good (AUC 0.873): similarity to the mentioned movies dominates (6.24) over stated needs (1.21) and popularity ($-$0.24), and removing genres barely changes Hit@1 (28.5 to 27.4).
\input{contents/tables/exp_explain}

\subsubsection{Order and Length of the Input}
Table~\ref{tab:exp_seq_position} uses 1,000 users with at least 50 interactions per dataset and three tests: how often each interface ranks the first-listed candidate first when the lists are in random order (chance: 5\%), with 5 or 50 history items; the Choice Hit@1 when the target is moved to a fixed position; and the symmetric KL divergence between the Choice distributions of 10 random orders of the same list.
Choice ranks the first-listed candidate first in 15.3\% of ML-1M lists with 5 history items and 11.9\% on Amazon, two to three times chance, while Noul and Score stay between 4.5\% and 6.1\%; a longer history weakens the bias (9.9\% and 8.2\% with 50 items).
Accuracy follows a U shape: Choice Hit@1 on ML-1M is 26.2 with the target first, 10.5 at position 15, and 19.0 at position 20, and on Amazon the last position is even the best (35.4); reordering the same list changes the Choice distribution substantially (KL 0.41 and 0.32).
\input{contents/tables/exp_seq_position}
For Table~\ref{tab:exp_seq_recency}, we find the history item most similar to the target (by bge-base embeddings) and move it to the oldest, the middle, or the newest position of the 50-item history, which JevK5 reads from oldest to newest.
Moving it to the oldest position, the start of the text, helps most (+8.1 on ML-1M, +3.0 on Amazon); the middle changes nothing, and the newest position helps little (+1.1 on ML-1M, not significant on Amazon), so JevK5 weighs the beginning of its input most, which in this rendering is the oldest part of the history.
\input{contents/tables/exp_seq_recency}
Table~\ref{tab:exp_seq_order} shuffles 10, 50, or 100\% of the positions, reverses the history, or replaces 10, 50, or 100\% of the items with random catalog items, and compares JevK5 Score with SASRec, BM25, and Qwen3.5-4B prompting on the same users.
Order barely matters to JevK5 and the prompted LLM: shuffling changes JevK5 by at most +2.1 points, and reversing the history, which puts the most recent items first, helps it (+6.7 on ML-1M, +2.3 on Amazon) and Qwen3.5-4B on ML-1M (+5.1), whereas SASRec loses 16.7 and 6.9 points under a full shuffle and 30.2 and 9.3 under reversal; BM25 ignores order, so its rows are exactly zero.
Wrong items hurt every method: replacing all 50 items costs JevK5 14.1 and 31.3 points, SASRec 59.3 and 46.1, BM25 11.7 and 11.5, and the prompted LLM 17.9 and 24.2, and replacing half already costs JevK5 10.5 points on Amazon.
\input{contents/tables/exp_seq_order}
Table~\ref{tab:exp_seq_length} keeps only the $k$ most recent items: $k$ from 5 to 50 on the 1,000 users with at least 50 interactions, and from 50 to 200 on the users with at least 200 (1,589 on ML-1M, 474 on Amazon); gray values are not significantly different from $k = 50$ on the same users.
On ML-1M, JevK5 is better with short histories (46.6--47.1 NDCG@5 for $k \le 20$ against 42.9 at $k = 50$), whereas on Amazon it needs about 20 items (44.8 at $k = 5$ and 46.7 at $k = 10$, both significantly below 50.3).
Beyond 50 items nothing changes for either model, and SASRec, which needs 10 to 20 items (53.8 at $k = 5$ on ML-1M), stays far ahead at every other length.
\input{contents/tables/exp_seq_length}

\subsubsection{Cross-Domain Recommendation}
\label{sec:app_cross}
Table~\ref{tab:exp_seq_cross_full} takes a user's history from Amazon Books and the candidates from Movies \& TV (a near domain) or CDs \& Vinyl (a far domain), with uniform or popularity-sampled negatives, on 2,000 users per pair; JevK5 uses Score and is compared with Qwen3.5-4B prompting and the popularity ranker.
JevK5 beats Qwen3.5-4B in three of four settings, most on Books$\to$Movies (30.7 against 25.8 NDCG@5 with uniform negatives), and Hit@1 shows the same pattern (16.0 against 12.7).
Popularity wins with uniform negatives (61.2 and 42.3) but not with popular ones, where JevK5 is best on Books$\to$Movies and all methods are within 0.4 points on Books$\to$CDs; every method scores lower on the far domain, and JevK5 loses about 10 points from movies to music.
\input{contents/tables/exp_seq_cross_full}

\subsection{Conversational Recommendation}
\label{sec:app_conv}

\subsubsection{Datasets, Overall Performance, and Efficiency}
ReDial and INSPIRED are collected movie-recommendation chats and Reddit-Movie is built from Reddit threads~\citep[see also][]{xie2024neighborhood}; every movie recommended in a system turn is one instance, the state is all turns before that turn, and the negatives come from the whole catalog.
We use all ReDial and INSPIRED test instances and a random 4,000 of the 19,630 Reddit-Movie ones (Table~\ref{tab:exp_datasets_conv}); the trained baselines learn from the sequences of movies mentioned in the training dialogues.
\input{contents/tables/exp_datasets_conv}
Table~\ref{tab:exp_interfaces_conv} repeats the interface comparison on the dialogue datasets.
The interfaces are much closer here: for JevK5 and Winnow-E4B they differ by at most 2.8 NDCG@10 and 2.5 NDCG@1, with Score best for JevK5 on two of the three datasets and no clear winner for Winnow-E4B.
OpenJev gains most from Choice on Reddit-Movie and Inspired (70.9 against 68.7 and 72.1 against 66.6 NDCG@10 for Noul), while on ReDial its Score is best (74.2).
\input{contents/tables/exp_interfaces_conv}
Table~\ref{tab:exp_speed} times one full ranking of 20 candidates, one request at a time, on 200 instances per dataset after 10 warm-up instances, with each system on its own A100 GPU: JevK5 runs in plain PyTorch, Winnow-E4B on a llama.cpp server with 8-bit weights, OpenJev on vLLM with FP8 weights, and Qwen3.5-4B on vLLM.
With one listwise question, every Large Decision Model answers in 0.18--0.39 seconds on ML-1M and 0.10--0.15 seconds on ReDial, against 8.9 and 1.3 seconds for prompting, whose time also varies widely (95th percentile 28.9 and 14.3 seconds).
The per-candidate interfaces ask 20 questions and take two to thirteen times longer than Choice: Winnow-E4B answers them fastest (0.36--0.42 seconds on ML-1M), JevK5 needs 1.4 seconds, and OpenJev 5.0--5.2 seconds, about as long as prompting on ReDial (1.1--1.3 against 1.3 seconds); the trained and text-only rankers need under 12 milliseconds.
\input{contents/tables/exp_speed}

\subsubsection{What JevK5 Relies On}
Table~\ref{tab:exp_conv_pop} repeats the popularity and title experiment on ReDial: popularity is the number of mentions in the training dialogues, and hidden titles are replaced by descriptions written by Qwen3.5-4B (genres and a short synopsis, without the title, names, or year).
The pattern matches the sequential datasets, with titles mattering even more: popular negatives cost 8.7 NDCG@5 and hidden titles 16.3, and with hidden titles the top pick is much less popular than the target (lift $-$21.4); part of the hidden-title loss may stem from the descriptions themselves, whose plots of obscure films are often invented.
\input{contents/tables/exp_conv_pop}
For Table~\ref{tab:exp_conv_summary}, Qwen3.5-4B summarizes each dialogue in at most 100 words (what the user wants, what the user does not want, and the movies mentioned), which replaces the dialogue either alone or together with the last two turns.
As with histories, the original text is better: the summary lowers NDCG@5 by 7.3 points, and adding the last two turns recovers only 0.8 of them.
\input{contents/tables/exp_conv_summary}
Table~\ref{tab:exp_conv_mentions} uses the 3,518 ReDial instances whose mentioned movies can all be located in the text and edits the mentions in four ways: swapping them among their positions, keeping only the mentions, removing them while keeping the other words, or replacing them with random movies.
The movie names carry most of the signal: removing them costs 10.3 NDCG@5 and replacing them with random movies 13.1, whereas keeping only the mentions costs 4.6 and swapping their positions changes nothing, in line with the explanation experiment (Appendix~\ref{sec:app_explain}), where similarity to the mentioned movies was the strongest driver.
\input{contents/tables/exp_conv_mentions}

\subsubsection{Position, Length, and Stated Dislikes}
Table~\ref{tab:exp_conv_position} repeats the position tests on all 4,709 ReDial instances, with either only the last user turn or the full dialogue as the state.
The first-position bias is strongest with the least context: Choice ranks the first-listed candidate first in 19.3\% of lists with only the last turn and 10.6\% with the full dialogue, while Noul and Score stay at or below chance (4.2--4.5\%).
With the full dialogue, Choice Hit@1 falls from 52.6 with the target first to 40.1 at position 10 and recovers to 45.3 at position 20, and reordering the list changes the Choice distribution by a KL of 0.34.
\input{contents/tables/exp_conv_position}
Table~\ref{tab:exp_conv_length} keeps only the last 1, 2, 4, or 6 turns of the 2,105 ReDial dialogues that have at least six turns before the recommendation.
More conversation always helps: NDCG@5 rises from 42.5 with the last turn to 55.1 with two, 63.3 with four, 65.2 with six, and 66.7 with all turns; every shortened dialogue is significantly worse, and the gain flattens after about four turns.
\input{contents/tables/exp_conv_length}
For Table~\ref{tab:exp_conv_negation}, Qwen3.5-4B adds one sentence to the last user turn of 440 sampled ReDial dialogues: a dislike of one of the target's genres when the target's genres are known (105 dialogues), and otherwise ``nothing like'' another movie mentioned in the dialogue (335).
Five candidates that match the dislike join each list, the same dialogues and lists are scored with and without the sentence, and a Noul question asks directly whether the user does not want X.
JevK5 recognizes the dislike: the Noul probability rises from 46.6\% to 86.4\%, and it tells rewritten from original dialogues apart with an AUC of 0.963.
Its ranking follows the dislike only partly: unwanted items fill 34.7\% of the top five without the sentence and still 22.8\% with it, slightly above the 20\% a random order would give, and 69.1\% of the dialogues keep at least one unwanted item in the top five; genre dislikes are followed better (24.4\% to 12.6\%) than dislikes of a named movie (38.0\% to 26.0\%).
Because the genre dislike names one of the target's own genres, the target's lower NDCG@5 in that variant (54.5 to 24.8) is the expected response, not an error.
\input{contents/tables/exp_conv_negation}

\subsection{Generative Recommendation}
\label{sec:app_gen}

\subsubsection{The Generator}
TIGER~\cite{rajput2023tiger} represents each item by three codes of 256 values, learned by a residual quantizer on Sentence-T5 embeddings of the item text (plus an extra code that separates colliding items), and a small encoder--decoder generates the codes of the next item with a beam of 20.
We train it on ML-1M and Amazon with Adam and dead-code restarts, because the original Adagrad setting collapsed most items onto a few codes in our runs (Table~\ref{tab:exp_gen_tiger}).
The codes are healthy, with 0.05\% and 4.7\% of items colliding, and the full-catalog Recall@10 of 22.9 and 13.5 is in the range reported for TIGER; on the 20-candidate benchmark TIGER nearly matches SASRec on ML-1M (80.1 against 81.0 NDCG@10) and trails it by seven points on Amazon (75.2 against 82.2).
\input{contents/tables/exp_gen_tiger}

\subsubsection{The Decision Model after a Generator}
Table~\ref{tab:exp_gen_coverage} describes the candidate lists: TIGER decodes the first $\ell$ codes, the group holds every item under that prefix, and the 20 items that TIGER scores highest are given to JevK5; the TIGER beam is its top 20 items, and SASRec's top 20 serve as a reference, and only users whose target is in the list are scored.
Coverage is low: the prefix lists hold the target for 5 to 10\% of the users and the SASRec lists for 38\% and 20\%; at depth 1 the group holds 19 items on ML-1M but 275 on Amazon, where keeping only TIGER's 20 best items loses some targets (14.4\% lie under the prefix, 9.9\% in the list), and at depths 2 and 3 the groups hold one to six items, so there is little left to decide.
\input{contents/tables/exp_gen_coverage}
Table~\ref{tab:exp_gen_prefix} compares the generator's own order of these lists with JevK5 Choice, for NDCG@5 and Hit@1.
JevK5 wins only on the large depth-1 groups of Amazon (+3.5 NDCG@5 and +8.3 Hit@1); on ML-1M it loses at depth 1 ($-$15.2 and $-$21.8), the deeper prefixes are ties at nearly perfect scores, and on SASRec's top 20 it loses clearly on both datasets ($-$10.2 and $-$14.7 NDCG@5).
\input{contents/tables/exp_gen_prefix}
Table~\ref{tab:exp_gen_beam} re-ranks TIGER's top-20 beam with JevK5 Choice and with Qwen3.5-4B prompting; ``all'' counts every test user with a miss as 0, and ``rec.'' only the users whose target is in the beam (31.9\% on ML-1M, 15.7\% on Amazon).
TIGER's own beam score gives the best order on both datasets (32.7 against 25.7 NDCG@5 for JevK5 on ML-1M, 61.3 against 45.8 on Amazon), since every candidate is an item the generator itself finds likely.
Between the two zero-shot re-rankers the result is mixed: JevK5 is better than Qwen3.5-4B on Amazon NDCG@5 (+3.8), Qwen3.5-4B is better on ML-1M Hit@1 (+4.8), and the other two differences are not significant.
\input{contents/tables/exp_gen_beam}

\subsubsection{Confidence on Hard Candidates}
Table~\ref{tab:exp_gen_conf} asks whether JevK5's confidence stays informative on generator candidates: for each list we take the top Choice probability and measure how well it separates correct from wrong top picks (AUC) and its calibration error (ECE, 10 bins), excluding single-item lists; the gate uses JevK5's order only when the margin between its two highest probabilities exceeds a threshold chosen on a random half of the users, and TIGER's order otherwise, and is evaluated on the other half.
On Amazon, confidence is informative with random negatives (AUC 0.79, ECE 0.010) but less so on generator candidates (AUC 0.65--0.74, ECE 0.066 or more), and on ML-1M it is weak throughout (AUC 0.66 with random negatives, 0.56 on the beam).
The gate helps only where JevK5 itself beats TIGER, on Amazon depth-1 groups (+6.5 NDCG@5); elsewhere it falls back to TIGER's order and changes nothing.
\input{contents/tables/exp_gen_conf}

\subsection{Earlier Analyses}
\label{sec:app_earlier}
This part keeps the analyses of an earlier draft, which used a partly different set of datasets and runs.

\subsubsection{Experimental Setup}\label{sec:appendix}\label{sec:setup}

\paragraph{Datasets.}
Table~\ref{tab:data} reports the catalog and evaluation sizes. In LastFM-1K, an artist's first listen is the interaction. The history-length comparisons use users with at least 50 interactions. The reported Beauty catalog sizes differ between the main benchmark and the history analysis, so we interpret perturbations within the corresponding evaluation cohort.

\paragraph{Protocol.}
For interaction logs we reserve each user's last item for testing and the previous item for validation. Negatives exclude items in that user's interaction record. For dialogue data, each recorded recommended movie defines a target. The same randomized candidate lists are shared within a comparison, and ties are broken at random.

\paragraph{Decision models and readouts.}
The released checkpoints are JevK5, Winnow-E4B, and OpenJev. For the Gemma 4 E4B backbone, the \href{https://ai.google.dev/gemma/docs/core/model_card_4}{model card} reports 4.5B effective parameters and 8B including embeddings. Section~\ref{sec:method} defines the three score functions. Across models, the wording and answer options are fixed for each interface. Noul uses a binary answer, whereas Score uses five ordered response levels.

\paragraph{Baselines.}
The trained baselines use RecBole and the hyperparameters of \citet{hou2024llmrank}. BM25 uses title overlap with the history or dialogue. The prompting baseline reads numbered candidates, uses greedy decoding with thinking disabled, and appends omitted indices in random order.

\begin{table*}[t]
\begin{minipage}{\textwidth}
{\captionsetup{type=table}
\centering
\small
\begin{tabular}{llrrr}
\toprule
Dataset & Type & Items & Train & Test instances \\
\midrule
ML-1M & interactions & 3,416 & 999,611 interactions & 6,040 \\
Beauty & interactions & 32,112 & 485,331 interactions & 6,000 \\
ReDial & dialogues & 6,281 & 10,005 dialogues & 4,316 \\
INSPIRED & dialogues & 1,123 & 883 dialogues & 212 \\
Reddit-Movie & dialogues & 7,506 & 72,188 dialogues & 18,278 \\
\midrule
ML-1M ($\geq$50) & interactions & 3,416 & 999,611 interactions & 1,000 \\
Beauty ($\geq$50) & interactions & 207,639 & 6,624,108 interactions & 1,000 \\
LastFM ($\geq$50) & interactions & 22,285 & 633,132 interactions & 956 \\
\bottomrule
\end{tabular}
\caption{Dataset statistics. For dialogue datasets, training dialogues are used only by the trained baselines, and a test instance is one recommended movie in one recommender turn. The last three rows are the subsets used in the history length and perturbation studies.}
\label{tab:data}
}
\end{minipage}
\end{table*}
\subsubsection{Full Ranking and Interface Comparisons}\label{sec:full_performance}
\input{contents/tables/benchmark_placement}
\paragraph{Overall ranking performance}
Table~\ref{tab:rq1_full} gives NDCG at cutoffs 1, 5, 10, and 20. All methods score the same candidate lists. The dialogue baselines train on movie sequences extracted from the conversations.

\paragraph{Interface comparisons and candidate position}
\begin{table}[t]
\input{contents/exhibits/interfaces}
\end{table}
Table~\ref{tab:modes} compares all model--dataset pairs under Choice, Noul, and Score. The best interface varies with both the dataset and the model.

\input{contents/tables/position_table}
On ReDial, 17\% of generated rankings reproduce the input order exactly and 25\% put the first-listed candidate first. These observations complement the position-frequency check in Table~\ref{tab:position}.

\paragraph{Prompting the same backbone}
Between 73\% and 82\% of generated rankings contain all 20 indices, and fewer than 6\% contain fewer than ten. Completing missing indices affects the evaluation of a generated list. Its effect is not isolated by the comparison with JevK5.

\input{contents/layout/confidence_definitions}
\begin{table*}[t]
\begin{minipage}{\textwidth}
{\captionsetup{type=table}

\centering
\small
\setlength{\tabcolsep}{3pt}
\begin{tabular}{lllrrrrrrr}
\toprule
Dataset & Model & Mode & \shortstack{AUROC\\top} & \shortstack{AUROC\\margin} & \shortstack{AUROC\\certainty} & \shortstack{Hit@1\\all} & \shortstack{Hit@1\\top 50\%} & \shortstack{Hit@1\\top 20\%} & \shortstack{ECE\\top} \\
\midrule
\multirow{9}{*}{ML-1M} & JevK5 & choice & 0.640 & 0.634 & 0.612 & 16.8 & 21.7 & 29.9 & 0.067 \\
 & JevK5 & noul & 0.552 & 0.573 & 0.449 & 7.7 & 9.0 & 12.2 & -- \\
 & JevK5 & score & 0.591 & 0.611 & 0.472 & 22.6 & 28.1 & 34.9 & -- \\
 & Winnow-E4B & choice & 0.524 & 0.488 & 0.535 & 6.9 & 6.6 & 7.4 & 0.107 \\
 & Winnow-E4B & noul & 0.456 & 0.522 & 0.542 & 7.8 & 8.1 & 8.9 & -- \\
 & Winnow-E4B & score & 0.544 & 0.592 & 0.546 & 21.7 & 26.3 & 32.9 & -- \\
 & OpenJev & choice & 0.699 & 0.690 & 0.679 & 33.6 & 45.5 & 61.8 & 0.046 \\
 & OpenJev & noul & 0.521 & 0.601 & 0.518 & 19.5 & 24.0 & 29.8 & -- \\
 & OpenJev & score & 0.635 & 0.663 & 0.538 & 36.6 & 47.7 & 59.1 & -- \\
\midrule
\multirow{9}{*}{Beauty} & JevK5 & choice & 0.678 & 0.668 & 0.664 & 18.9 & 26.3 & 38.2 & 0.135 \\
 & JevK5 & noul & 0.548 & 0.588 & 0.453 & 16.1 & 19.5 & 22.8 & -- \\
 & JevK5 & score & 0.539 & 0.571 & 0.534 & 14.5 & 16.8 & 20.6 & -- \\
 & Winnow-E4B & choice & 0.631 & 0.602 & 0.641 & 13.8 & 17.3 & 22.0 & 0.100 \\
 & Winnow-E4B & noul & 0.508 & 0.568 & 0.527 & 13.7 & 15.7 & 19.3 & -- \\
 & Winnow-E4B & score & 0.567 & 0.604 & 0.592 & 19.1 & 23.2 & 29.7 & -- \\
 & OpenJev & choice & 0.701 & 0.689 & 0.685 & 24.1 & 33.5 & 48.5 & 0.054 \\
 & OpenJev & noul & 0.598 & 0.651 & 0.598 & 23.2 & 30.3 & 41.8 & -- \\
 & OpenJev & score & 0.654 & 0.669 & 0.613 & 23.7 & 32.2 & 44.9 & -- \\
\bottomrule
\end{tabular}
\caption{Confidence signals: interaction datasets. AUROC measures discrimination; Hit@1 is accuracy (\%) at the indicated margin-selected coverage. ECE is defined only for Choice.}
\label{tab:rq5}

}

\end{minipage}
\end{table*}
For OpenJev Choice, top-signal AUROC is 0.776 on ReDial, 0.765 on Reddit-Movie and 0.734 on INSPIRED. On ML-1M, retaining the half and fifth of instances with the largest margins raises Hit@1 from 33.6\% to 45.5\% and 61.8\%, respectively. These are conditional accuracies on successively smaller subsets.

\begin{table*}[t]
\begin{minipage}{\textwidth}
{\captionsetup{type=table}

\centering
\small
\setlength{\tabcolsep}{3pt}
\begin{tabular}{lllrrrrrrr}
\toprule
Dataset & Model & Mode & \shortstack{AUROC\\top} & \shortstack{AUROC\\margin} & \shortstack{AUROC\\certainty} & \shortstack{Hit@1\\all} & \shortstack{Hit@1\\top 50\%} & \shortstack{Hit@1\\top 20\%} & \shortstack{ECE\\top} \\
\midrule
\multirow{9}{*}{ReDial} & JevK5 & choice & 0.772 & 0.765 & 0.756 & 42.9 & 62.0 & 80.9 & 0.010 \\
 & JevK5 & noul & 0.658 & 0.718 & 0.619 & 45.0 & 59.9 & 77.1 & -- \\
 & JevK5 & score & 0.687 & 0.693 & 0.681 & 47.7 & 61.4 & 73.3 & -- \\
 & Winnow-E4B & choice & 0.779 & 0.767 & 0.763 & 46.5 & 66.3 & 84.5 & 0.036 \\
 & Winnow-E4B & noul & 0.683 & 0.711 & 0.529 & 44.7 & 60.3 & 70.9 & -- \\
 & Winnow-E4B & score & 0.688 & 0.703 & 0.611 & 48.5 & 63.1 & 75.2 & -- \\
 & OpenJev & choice & 0.776 & 0.768 & 0.762 & 54.3 & 74.7 & 89.5 & 0.028 \\
 & OpenJev & noul & 0.690 & 0.713 & 0.670 & 49.4 & 64.8 & 76.7 & -- \\
 & OpenJev & score & 0.691 & 0.705 & 0.691 & 53.9 & 68.6 & 81.3 & -- \\
\midrule
\multirow{9}{*}{Reddit} & JevK5 & choice & 0.747 & 0.735 & 0.741 & 40.2 & 56.6 & 73.6 & 0.095 \\
 & JevK5 & noul & 0.682 & 0.700 & 0.666 & 40.1 & 53.6 & 68.5 & -- \\
 & JevK5 & score & 0.682 & 0.675 & 0.680 & 40.1 & 52.0 & 66.2 & -- \\
 & Winnow-E4B & choice & 0.760 & 0.748 & 0.749 & 39.4 & 56.8 & 74.8 & 0.063 \\
 & Winnow-E4B & noul & 0.697 & 0.724 & 0.654 & 43.1 & 59.1 & 75.4 & -- \\
 & Winnow-E4B & score & 0.692 & 0.700 & 0.678 & 42.8 & 56.8 & 71.0 & -- \\
 & OpenJev & choice & 0.765 & 0.756 & 0.757 & 51.6 & 70.8 & 86.3 & 0.056 \\
 & OpenJev & noul & 0.698 & 0.725 & 0.684 & 48.5 & 65.0 & 80.6 & -- \\
 & OpenJev & score & 0.693 & 0.737 & 0.692 & 50.2 & 67.5 & 83.5 & -- \\
\midrule
\multirow{9}{*}{INSPIRED} & JevK5 & choice & 0.689 & 0.674 & 0.692 & 36.8 & 44.3 & 61.9 & 0.118 \\
 & JevK5 & noul & 0.630 & 0.670 & 0.607 & 38.7 & 48.1 & 69.0 & -- \\
 & JevK5 & score & 0.675 & 0.672 & 0.665 & 34.9 & 46.2 & 57.1 & -- \\
 & Winnow-E4B & choice & 0.763 & 0.722 & 0.753 & 38.7 & 52.8 & 78.6 & 0.088 \\
 & Winnow-E4B & noul & 0.684 & 0.713 & 0.602 & 34.0 & 49.1 & 61.9 & -- \\
 & Winnow-E4B & score & 0.656 & 0.690 & 0.615 & 38.2 & 55.7 & 54.8 & -- \\
 & OpenJev & choice & 0.734 & 0.729 & 0.736 & 50.9 & 68.9 & 88.1 & 0.118 \\
 & OpenJev & noul & 0.667 & 0.700 & 0.667 & 46.2 & 60.4 & 73.8 & -- \\
 & OpenJev & score & 0.640 & 0.716 & 0.652 & 48.1 & 65.1 & 78.6 & -- \\
\bottomrule
\end{tabular}
\caption{Confidence signals: conversational datasets. AUROC measures discrimination; Hit@1 is accuracy (\%) at the indicated margin-selected coverage. ECE is defined only for Choice.}
\label{tab:rq5_conv}

}

\end{minipage}
\end{table*}
The usefulness of confidence depends on the model and interface. Winnow-E4B Choice has a margin AUROC of 0.488 on ML-1M, and retaining the half with the largest margins gives 6.6\% Hit@1, compared with 6.9\% over all instances. With Score, its margin AUROC rises to 0.592. Thus, a probability output does not guarantee a useful confidence signal. Winnow-E4B also shows strong candidate position bias in the separate history experiment, although these results do not establish that position bias causes the weak confidence signal.

\begin{figure*}[t]
\centering
\input{contents/exhibits/calibration}
\end{figure*}
Calibration also varies across datasets. Figure~\ref{fig:rq5reliability} compares Choice probabilities with observed accuracy. OpenJev has an ECE of 0.028 on ReDial and 0.046 on ML-1M, but its ECE rises to 0.118 on INSPIRED. JevK5 ranges from 0.010 on ReDial to 0.135 on Beauty. A model can therefore assign higher confidence to more accurate subsets without its probability values closely matching the actual success rates in every setting. Both properties need to be checked before these values are used to decide which recommendations to return.

  \input{contents/layout/context_paired}

\begin{figure*}[t]
\begin{minipage}{\textwidth}
\begin{center}
\centering
\includegraphics[width=\textwidth,height=0.38\textheight,keepaspectratio]{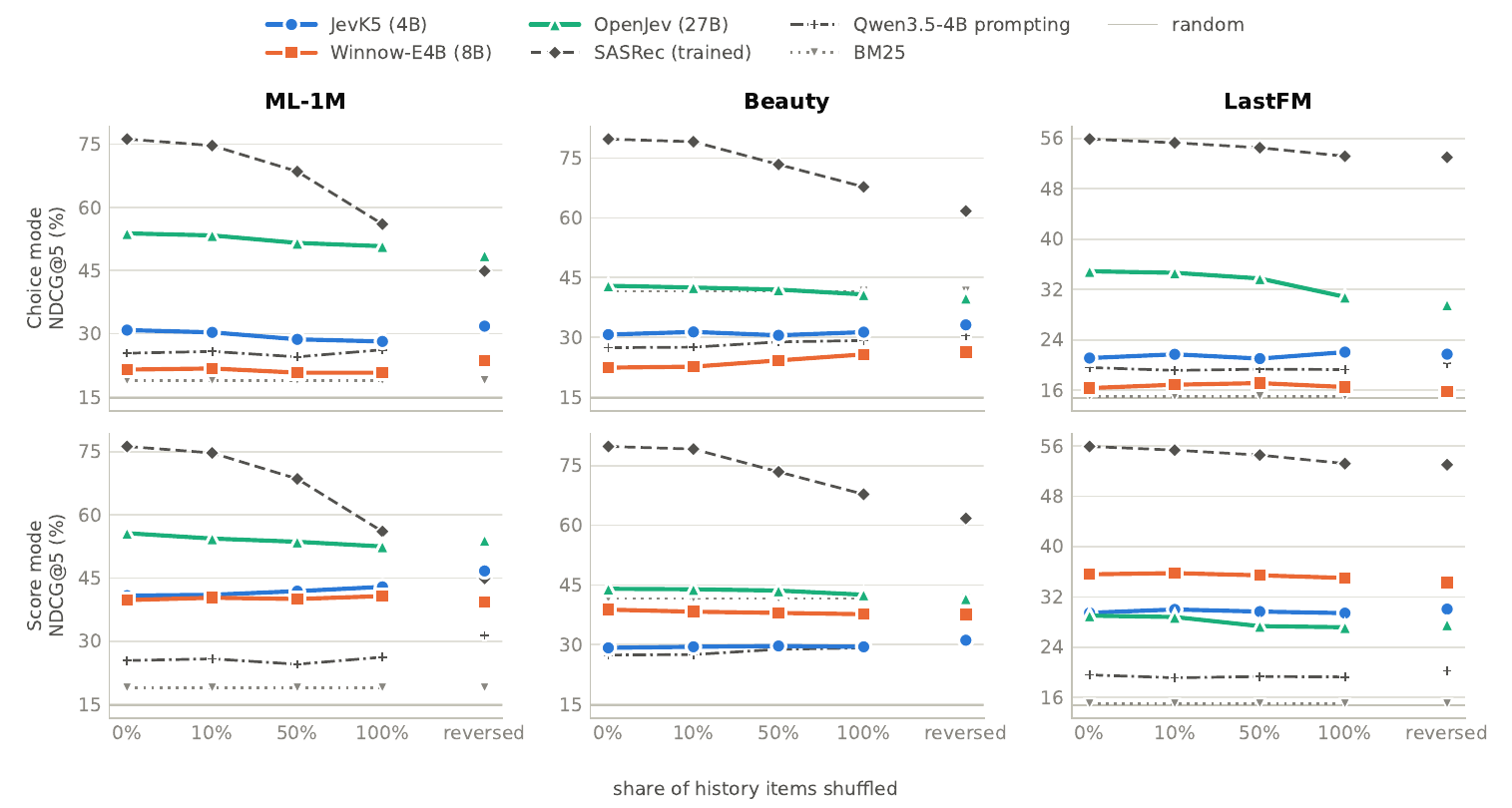}
\includegraphics[width=\textwidth,height=0.38\textheight,keepaspectratio]{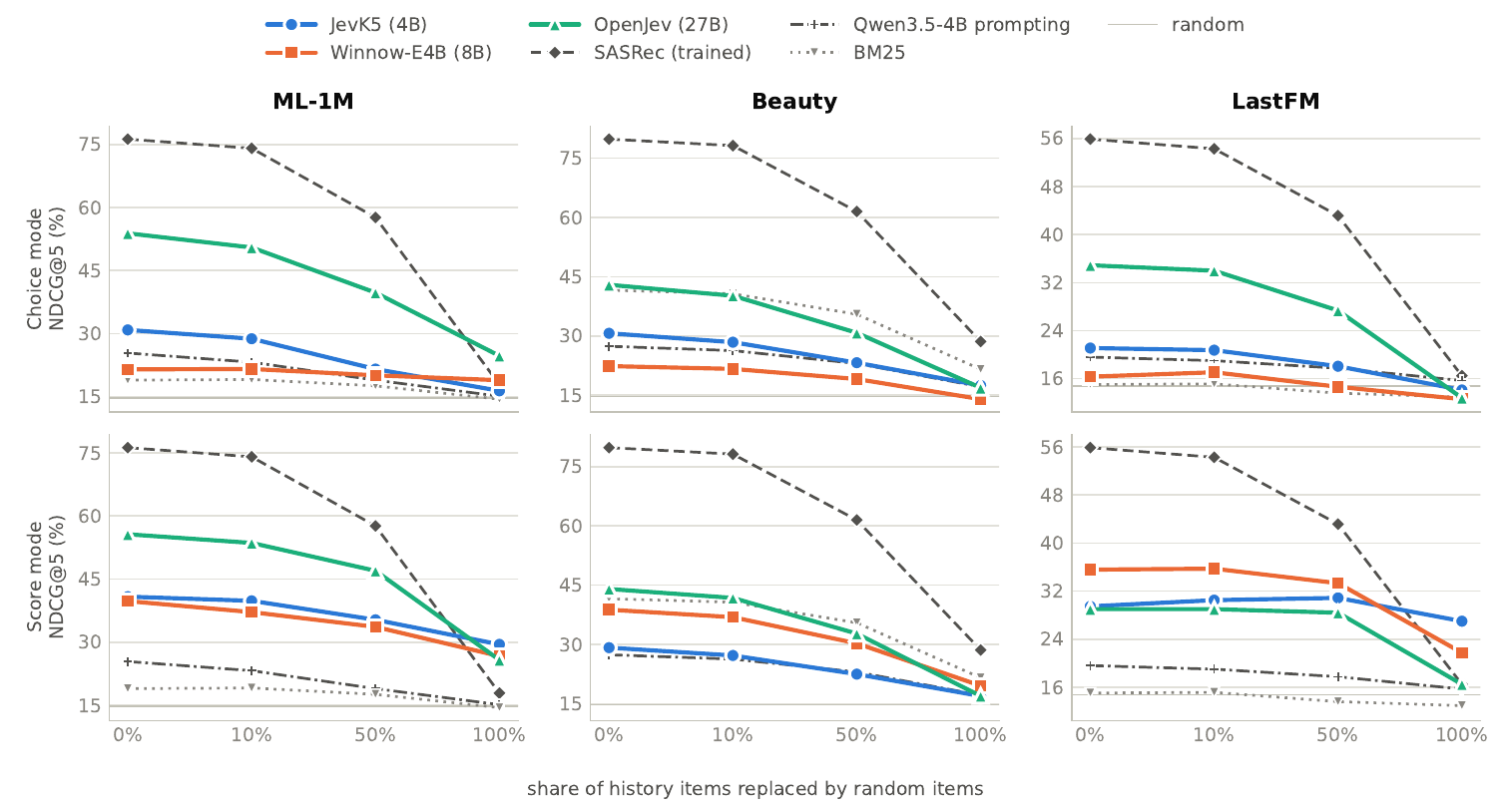}
\captionof{figure}{NDCG@5 after changing history order or content. The upper panels show partial shuffling and full reversal. The lower panels show replacement with random catalog items. Every condition uses the same evaluation instances as the original history.}
\label{fig:rq4}
\end{center}
\end{minipage}
\end{figure*}
\subsubsection{History Order and Content}\label{sec:history_details}
Besides full shuffles, Figure~\ref{fig:rq4} shows partial shuffles and complete reversals. On ML-1M, JevK5 Score gains 5.9 NDCG@5 points after reversal while SASRec loses 31.3. The direction of an order effect depends on the ranker.

\begin{table*}[t]
\begin{minipage}{\textwidth}
{\captionsetup{type=table}

\centering
\small
\setlength{\tabcolsep}{3pt}
\begin{tabular}{lllrrrrrrrr}
\toprule
Dataset & Model & Mode & clean & shuf. 10 & shuf. 50 & shuf. 100 & reverse & repl. 10 & repl. 50 & repl. 100 \\
\midrule
\multirow{9}{*}{ML-1M} & JevK5 & choice & 30.9 & -0.5 & -2.2$^*$ & -2.7$^*$ & +0.9 & -2.1$^*$ & -9.3$^*$ & -14.5$^*$ \\
 & JevK5 & score & 40.8 & +0.2 & +1.1 & +2.1$^*$ & +5.9$^*$ & -1.0 & -5.5$^*$ & -11.3$^*$ \\
 & Winnow-E4B & choice & 21.5 & +0.3 & -0.7 & -0.7 & +2.1$^*$ & +0.1 & -1.4$^*$ & -2.6$^*$ \\
 & Winnow-E4B & score & 39.8 & +0.6 & +0.3 & +0.9 & -0.4 & -2.6$^*$ & -6.1$^*$ & -13.1$^*$ \\
 & OpenJev & choice & 53.9 & -0.5 & -2.3$^*$ & -3.0$^*$ & -5.2$^*$ & -3.4$^*$ & -14.1$^*$ & -29.1$^*$ \\
 & OpenJev & score & 55.6 & -1.3$^*$ & -2.0$^*$ & -3.1$^*$ & -1.6$^*$ & -2.1$^*$ & -8.7$^*$ & -29.9$^*$ \\
 & SASRec & -- & 76.2 & -1.5$^*$ & -7.7$^*$ & -20.2$^*$ & -31.3$^*$ & -2.2$^*$ & -18.6$^*$ & -58.3$^*$ \\
 & Qwen3.5-4B & prompt & 25.4 & +0.4 & -0.9 & +0.8 & +6.0$^*$ & -2.2$^*$ & -6.4$^*$ & -10.3$^*$ \\
 & BM25 & -- & 18.9 & +0.0 & +0.0 & +0.0 & +0.0 & +0.2 & -1.4 & -4.5$^*$ \\
\midrule
\multirow{9}{*}{Beauty} & JevK5 & choice & 30.7 & +0.7 & -0.2 & +0.6 & +2.4$^*$ & -2.3$^*$ & -7.4$^*$ & -13.2$^*$ \\
 & JevK5 & score & 29.2 & +0.3 & +0.5 & +0.3 & +1.9$^*$ & -2.0$^*$ & -6.7$^*$ & -12.2$^*$ \\
 & Winnow-E4B & choice & 22.4 & +0.2 & +1.8$^*$ & +3.3$^*$ & +3.9$^*$ & -0.7 & -3.3$^*$ & -8.4$^*$ \\
 & Winnow-E4B & score & 38.8 & -0.5 & -0.8 & -1.2 & -1.2 & -1.9$^*$ & -8.5$^*$ & -19.2$^*$ \\
 & OpenJev & choice & 43.0 & -0.4 & -1.0 & -2.2$^*$ & -3.1$^*$ & -2.8$^*$ & -12.1$^*$ & -26.0$^*$ \\
 & OpenJev & score & 44.0 & -0.1 & -0.4 & -1.5$^*$ & -2.4$^*$ & -2.3$^*$ & -11.3$^*$ & -27.1$^*$ \\
 & SASRec & -- & 79.8 & -0.7 & -6.4$^*$ & -12.0$^*$ & -18.1$^*$ & -1.6$^*$ & -18.3$^*$ & -51.2$^*$ \\
 & Qwen3.5-4B & prompt & 27.4 & +0.1 & +1.4 & +1.8 & +3.0$^*$ & -1.1 & -4.4$^*$ & -10.2$^*$ \\
 & BM25 & -- & 41.6 & +0.0 & +0.0 & +0.0 & +0.0 & -0.9$^*$ & -6.1$^*$ & -20.0$^*$ \\
\midrule
\multirow{9}{*}{LastFM} & JevK5 & choice & 21.1 & +0.6 & -0.1 & +0.9 & +0.6 & -0.4 & -3.0$^*$ & -7.0$^*$ \\
 & JevK5 & score & 29.5 & +0.5 & +0.2 & -0.1 & +0.6 & +1.0 & +1.4 & -2.5$^*$ \\
 & Winnow-E4B & choice & 16.3 & +0.5 & +0.8 & +0.2 & -0.5 & +0.7 & -1.7$^*$ & -3.7$^*$ \\
 & Winnow-E4B & score & 35.6 & +0.2 & -0.2 & -0.6 & -1.3$^*$ & +0.2 & -2.3$^*$ & -13.8$^*$ \\
 & OpenJev & choice & 34.9 & -0.2 & -1.1 & -4.1$^*$ & -5.3$^*$ & -0.9 & -7.5$^*$ & -22.1$^*$ \\
 & OpenJev & score & 29.0 & -0.2 & -1.7$^*$ & -1.8$^*$ & -1.4 & -0.0 & -0.6 & -12.5$^*$ \\
 & SASRec & -- & 55.9 & -0.6 & -1.4 & -2.7$^*$ & -2.9$^*$ & -1.6$^*$ & -12.7$^*$ & -39.4$^*$ \\
 & Qwen3.5-4B & prompt & 19.6 & -0.5 & -0.3 & -0.3 & +0.7 & -0.6 & -1.9$^*$ & -3.9$^*$ \\
 & BM25 & -- & 15.0 & +0.0 & +0.0 & +0.0 & +0.0 & +0.1 & -1.4$^*$ & -2.1$^*$ \\
\bottomrule
\end{tabular}
\caption{Effect of perturbing the state: NDCG@5 (\%) on the clean state and the paired change under each perturbation ($^*$ marks a 95\% confidence interval that excludes zero). Same users, targets and candidates within every column.}
\label{tab:rq4}

}

\end{minipage}
\end{table*}
Section~\ref{sec:exp_seq_order} describes the order and content changes applied to 50-item histories. Figure~\ref{fig:rq4} shows the curves. Table~\ref{tab:rq4} reports the original NDCG@5 and paired changes, with a mark for changes whose 95\% confidence intervals exclude zero.

The trained baseline shows that sensitivity to order also depends on the dataset. A full shuffle lowers SASRec by 20.2 points on ML-1M, and reversal lowers it by 31.3. On LastFM, the same changes cost only 2.7 and 2.9 points. BM25 is unchanged by reordering because it does not use item order, while Qwen3.5-4B prompting changes little under a full shuffle. Small changes after reordering therefore need to be considered together with the original ranking quality. For decision models, the larger losses after content replacement support a stronger dependence on item content, but do not establish that the models ignore sequence information entirely.

\subsubsection{Signals in Conversations}\label{sec:conversation_details}
\begin{figure*}[t]
\centering
\input{contents/exhibits/movie_mentions}
\end{figure*}
Section~\ref{sec:exp_conv_relies} examines movie mentions and surrounding language. We use only cases whose movie mentions can all be located in the text, giving 2,902 cases from ReDial, 56 from INSPIRED, and 4,000 from Reddit-Movie. Figure~\ref{fig:rq4conv} shows the results. Table~\ref{tab:rq4_conv} reports the original NDCG@5 and paired changes for all conditions.

Replacing mentions with random titles also has a larger effect on ReDial. OpenJev Score loses 15.5 points there, compared with 3.6 on Reddit-Movie. Swapping the existing titles has a smaller effect, costing 1.0 and 0.3 points, respectively. This experiment measures sensitivity to where movie names appear within otherwise unchanged sentences. It does not test whether the model understands the order of dialogue turns. The INSPIRED subset contains only 56 conversations with fully located mentions, so we treat its results with more caution. Taken together, these experiments show that the models' dependence on movie identities and surrounding language changes with the dataset.

\begin{table*}[t]
\begin{minipage}{\textwidth}
{\captionsetup{type=table}

\centering
\small
\begin{tabular}{lllrrrrr}
\toprule
Dataset & Model & Mode & clean & fake mentions & permute mentions & mentions only & no mentions \\
\midrule
\multirow{8}{*}{ReDial} & JevK5 & choice & 63.1 & -17.8$^*$ & -1.1$^*$ & -7.1$^*$ & -12.0$^*$ \\
 & JevK5 & score & 67.5 & -14.4$^*$ & -1.8$^*$ & -7.4$^*$ & -11.7$^*$ \\
 & Winnow-E4B & choice & 65.7 & -15.0$^*$ & -1.7$^*$ & -7.7$^*$ & -13.4$^*$ \\
 & Winnow-E4B & score & 67.2 & -13.5$^*$ & -2.4$^*$ & -9.0$^*$ & -12.6$^*$ \\
 & OpenJev & choice & 71.9 & -20.1$^*$ & -1.4$^*$ & -5.7$^*$ & -11.0$^*$ \\
 & OpenJev & score & 70.4 & -15.5$^*$ & -1.0$^*$ & -4.6$^*$ & -11.1$^*$ \\
 & Qwen3.5-4B & prompt & 49.2 & -12.8$^*$ & -0.2 & -14.9$^*$ & -9.3$^*$ \\
 & BM25 & -- & 20.1 & -4.1$^*$ & -0.0 & -0.4 & -4.1$^*$ \\
\midrule
\multirow{8}{*}{INSPIRED} & JevK5 & choice & 63.9 & -11.0$^*$ & -6.1 & -19.2$^*$ & -11.6$^*$ \\
 & JevK5 & score & 57.6 & -5.4 & +3.7 & -13.2$^*$ & -1.4 \\
 & Winnow-E4B & choice & 58.8 & -8.0$^*$ & -3.1 & -21.0$^*$ & -3.9 \\
 & Winnow-E4B & score & 58.0 & -2.3 & +2.6 & -20.4$^*$ & +0.8 \\
 & OpenJev & choice & 67.7 & -5.0 & -2.6 & -14.0$^*$ & -3.7 \\
 & OpenJev & score & 66.0 & -4.7$^*$ & +0.5 & -12.2$^*$ & -8.3$^*$ \\
 & Qwen3.5-4B & prompt & 39.6 & +0.9 & +0.8 & -16.0$^*$ & -3.6 \\
 & BM25 & -- & 17.9 & -3.0 & -0.5 & -7.2 & -2.9 \\
\midrule
\multirow{8}{*}{Reddit-Movie} & JevK5 & choice & 56.4 & -4.8$^*$ & -0.4 & -13.2$^*$ & -3.2$^*$ \\
 & JevK5 & score & 57.9 & -3.5$^*$ & -0.0 & -10.8$^*$ & -3.4$^*$ \\
 & Winnow-E4B & choice & 56.8 & -4.0$^*$ & -0.1 & -12.5$^*$ & -3.4$^*$ \\
 & Winnow-E4B & score & 60.1 & -3.4$^*$ & -0.1 & -16.4$^*$ & -3.6$^*$ \\
 & OpenJev & choice & 67.2 & -4.3$^*$ & +0.1 & -14.3$^*$ & -1.7$^*$ \\
 & OpenJev & score & 66.6 & -3.6$^*$ & -0.3 & -13.8$^*$ & -2.1$^*$ \\
 & Qwen3.5-4B & prompt & 50.7 & -4.5$^*$ & -0.2 & -19.0$^*$ & -2.3$^*$ \\
 & BM25 & -- & 17.6 & -1.0$^*$ & -0.0 & -2.2$^*$ & -1.0$^*$ \\
\bottomrule
\end{tabular}
\caption{NDCG@5 (\%) on the clean state and the paired change under each perturbation ($^*$ marks a 95\% confidence interval that excludes zero). Same users, targets and candidates within every column.}
\label{tab:rq4_conv}

}

\end{minipage}
\end{table*}
All conditions use the same users, targets, and candidate sets within each comparison. The main discussion is in Section~\ref{sec:exp_conv_relies}.

\input{contents/layout/retriever_setup}
\begin{table*}[t]
\begin{minipage}{\textwidth}
{\captionsetup{type=table}

\centering
\small
\begin{tabular}{lrrrrrrrr}
\toprule
Reranker & \multicolumn{3}{c}{ML-1M} & \multicolumn{3}{c}{Beauty} & \multicolumn{2}{c}{N@10, target found} \\
 & N@1 & N@5 & N@10 & N@1 & N@5 & N@10 & ML-1M & Beauty \\
\midrule
SASRec & 6.75 & 13.79 & 16.52 & 0.63 & 1.21 & 1.45 & 41.2 & 40.9 \\
BERT4Rec & 7.02 & 14.43 & 17.32 & 0.52 & 1.01 & 1.31 & 43.2 & 37.0 \\
Pop & 3.63 & 9.66 & 13.18 & 0.62 & 1.13 & 1.40 & 32.9 & 39.5 \\
BM25 & 3.18 & 7.41 & 10.37 & 0.63 & 1.23 & 1.43 & 25.9 & 40.3 \\
Qwen3.5-4B prompting & 2.65 & 7.11 & 10.19 & 0.40 & 0.91 & 1.14 & 25.4 & 32.2 \\
\midrule
JevK5 (Score) & 3.48 & 8.65 & 11.99 & 0.43 & 0.99 & 1.22 & 29.9 & 34.2 \\
Winnow-E4B (Score) & 3.13 & 8.08 & 11.37 & 0.55 & 1.13 & 1.37 & 28.3 & 38.7 \\
OpenJev (Score) & 5.13 & 10.75 & 13.90 & 0.63 & 1.23 & 1.48 & 34.6 & 41.6 \\
\midrule
SASRec + JevK5, rank fusion & 6.04 & 12.41 & 15.72 & 0.63 & 1.25 & 1.48 & 39.2 & 41.8 \\
SASRec + JevK5, confidence gate & 6.72 & 13.52 & 16.28 & 0.52 & 1.10 & 1.31 & 40.6 & 36.8 \\
SASRec + Winnow-E4B, rank fusion & 5.55 & 11.85 & 15.19 & 0.77 & 1.30 & 1.56 & 37.9 & 44.0 \\
SASRec + Winnow-E4B, confidence gate & 6.57 & 13.35 & 16.18 & 0.68 & 1.17 & 1.39 & 40.3 & 39.2 \\
SASRec + OpenJev, rank fusion & 6.95 & 13.34 & 16.64 & 0.80 & 1.35 & 1.63 & 41.5 & 45.8 \\
SASRec + OpenJev, confidence gate & 6.77 & 13.52 & 16.28 & 0.68 & 1.23 & 1.45 & 40.6 & 40.8 \\
\bottomrule
\end{tabular}
\caption{Retrieve-then-rerank. NDCG@$K$ (\%) over the 20 candidates retrieved by the trained SASRec, with a target that SASRec did not retrieve counted as zero. The retriever finds the target for 40.1\% of ML-1M users and 3.5\% of Beauty users. The last columns restrict to those users. Rank fusion is reciprocal rank fusion of SASRec's and the decision model's orders. The confidence gate keeps the decision model's order where its Score margin is high and SASRec's otherwise, with the threshold chosen on the other half of the users.}
\label{tab:rerank}

}

\end{minipage}
\end{table*}

On ML-1M the decision models cannot improve on the retriever's own order. Among the users whose target was retrieved, SASRec reaches 41.2 NDCG@10 and BERT4Rec 43.2, while OpenJev in Score mode reaches 34.6, JevK5 29.9 and Winnow-E4B 28.3. OpenJev exceeds Pop (32.9), BM25 (25.9), and prompting (25.4). JevK5 and Winnow-E4B exceed the latter two baselines but fall below Pop. Across all users, the paired difference between OpenJev and SASRec is $-$2.6 NDCG@10 points with a 95 percent interval from $-$3.3 to $-$2.0. On ML-1M, neither combination improves reliably on SASRec. Rank fusion of SASRec and OpenJev changes NDCG@10 by $+$0.1 points with an interval from $-$0.3 to $+$0.5, and the confidence gate learns to hand almost every user back to SASRec, ending 0.2 points below it. \par
On Beauty, OpenJev reaches 41.6 against 40.9 for SASRec among the 213 retrieved targets. Over all users, rank fusion gains 0.2 points with an interval that just excludes zero. The small number of retrieved targets limits interpretation.

\textbf{Finding.} The random-negative results do not predict a consistent improvement over the trained retriever on its own shortlist. The comparison covers two interaction datasets.

\subsubsection{Extended Related Work}\label{sec:extended_related}

\paragraph{Language models as recommendation rankers.}
Language models allow recommendation tasks to be expressed through text. P5 brings several recommendation tasks into a shared text generation framework using personalized prompts~\cite{geng2022p5}. \citet{hou2024llmrank} study a more direct use of language models as zero-shot rankers, where a model ranks candidate items given a user's interaction history. Other work improves recommendation through training~\cite{wu2025irpo,surana2026bootstrapping}. TALLRec tunes language models on recommendation data~\cite{bao2023tallrec}, while LLaRA combines item descriptions with embeddings learned by sequential recommenders~\cite{liao2024llara}. RecRanker trains language models on pointwise, pairwise, and listwise tasks and combines their outputs for ranking~\cite{luo2023recranker}. Together, these studies show that both the input representation and the ranking task can shape recommendation performance. More recently, \citet{lyu2026decisionreranking} evaluate Jev for recommendation reranking and examine the tradeoff between ranking quality and serving latency. Our work extends the study of decision models by comparing three decision interfaces and examining their probabilities and use of user context. We evaluate released models without further training on the target recommendation datasets.

\paragraph{Language models for conversational recommendation.}
Conversational recommendation requires models to infer preferences from dialogue~\cite{wu2021conversationalbandits,xia2023regulation,huang2025agentic}. ReDial and INSPIRED provide movie recommendation conversations that support research on this task~\cite{li2018redial,hayati2020inspired}. Earlier systems combine language processing with recommendation components. KBRD uses knowledge about entities to connect recommendation and response generation~\cite{chen2019kbrd}. UniCRS uses prompts that combine dialogue context with knowledge representations to support both tasks through a pretrained language model~\cite{wang2022unicrs}. \citet{he2023zeroshotcrs} show that large language models can make strong conversational recommendations without task-specific training and introduce a Reddit dataset containing naturally occurring recommendation requests. MemoCRS further uses memory to carry user preferences across dialogue sessions~\cite{xi2024memocrs}. These studies motivate the use of natural language as a source of preference information. We focus on ranking a fixed candidate set from an existing conversation. Our experiments examine how much conversation context is useful and how rankings change when movie mentions or the surrounding language are altered.

\paragraph{Diagnosing recommendation behavior.}
Several studies examine what language models know and which signals they use for recommendation. \citet{penha2020bert} probe pretrained BERT for knowledge about item content and relationships between items. \citet{hou2024llmrank} identify limited sensitivity to interaction order, along with popularity and candidate position biases in zero-shot ranking. \citet{he2023zeroshotcrs} separate item mentions from other dialogue content and show how these sources of information affect conversational recommendation. Evaluation choices also matter. \citet{lichtenberg2024popularity} study how to measure popularity bias and compare language models with conventional recommenders. \citet{wang2023ievalm} show the limits of evaluating conversational systems only through matches to recorded target items and propose evaluation with simulated user interactions. Our study follows this diagnostic approach and applies it to models that return probabilities over specified answers. We connect candidate position bias to the decision interface, examine confidence and calibration, and compare sensitivity to context length, history order, and content across interaction histories and conversations. We keep the evaluation instances and candidates fixed within each comparison. This design helps identify which input and interface changes affect ranking, while leaving the quality of an interactive conversation outside the scope of our evaluation.

%% file: contents/tables/exp_datasets_seq.tex
\begin{table}[!htbp]
\centering
\footnotesize
\setlength{\tabcolsep}{3pt}
\begin{tabular}{@{}lrrr@{}}
\toprule
Dataset & Users & Items & Evaluated \\
\midrule
ML-1M & 6,040 & 3,706 & 6,040 \\
Amazon M\&TV & 281,183 & 58,991 & 11,332 \\
Books$\to$Movies & 111,325$^\dagger$ & 58,991 & 2,000 \\
Books$\to$CDs & 33,391$^\dagger$ & 64,031 & 2,000 \\
\bottomrule
\end{tabular}
\caption{Sequential datasets. Cross-domain rows give the target catalog; the Amazon Books histories draw on 37,117 (Movies pair) and 39,965 (CDs pair) items. $^\dagger$Users active in both domains, from which 2,000 are sampled.}
\label{tab:exp_datasets_seq}
\end{table}

%% file: contents/tables/exp_interfaces_seq.tex
\begin{table}[!htbp]
\centering
\footnotesize
\setlength{\tabcolsep}{4pt}
\renewcommand{\arraystretch}{1.15}
\begin{tabular}{@{}c@{\hspace{2pt}}l*{2}{r}@{}}
\toprule
\multicolumn{2}{@{}l}{Interface} & ML-1M & Amazon \\
\midrule
\multicolumn{4}{c}{NDCG@10} \\
\midrule
\multirow{3}{*}{\rotatebox[origin=c]{90}{\scriptsize JevK5}} & Choice & 41.3 & 53.5 \\
 & Noul & \textbf{51.8} & 56.1 \\
 & Score & 51.4 & \textbf{56.8} \\
\cmidrule(l){2-4}
\multirow{3}{*}{\rotatebox[origin=c]{90}{\scriptsize Winnow-E4B}} & Choice & 39.9 & \textbf{53.8} \\
 & Noul & 42.7 & 50.8 \\
 & Score & \textbf{44.4} & 53.5 \\
\cmidrule(l){2-4}
\multirow{3}{*}{\rotatebox[origin=c]{90}{\scriptsize OpenJev}} & Choice & \textbf{66.9} & 61.3 \\
 & Noul & 60.3 & 60.9 \\
 & Score & 60.3 & \textbf{62.3} \\
\midrule
\multicolumn{4}{c}{NDCG@1 (= Hit@1)} \\
\midrule
\multirow{3}{*}{\rotatebox[origin=c]{90}{\scriptsize JevK5}} & Choice & 19.4 & 33.0 \\
 & Noul & 25.1 & 33.6 \\
 & Score & \textbf{25.3} & \textbf{34.0} \\
\cmidrule(l){2-4}
\multirow{3}{*}{\rotatebox[origin=c]{90}{\scriptsize Winnow-E4B}} & Choice & 16.3 & \textbf{32.8} \\
 & Noul & 18.2 & 29.2 \\
 & Score & \textbf{20.1} & 30.6 \\
\cmidrule(l){2-4}
\multirow{3}{*}{\rotatebox[origin=c]{90}{\scriptsize OpenJev}} & Choice & \textbf{43.4} & 40.3 \\
 & Noul & 35.3 & 39.9 \\
 & Score & 35.1 & \textbf{40.6} \\
\bottomrule
\end{tabular}
\caption{The three interfaces of each Large Decision Model on the sequential datasets ($\times$100). Bold: best interface per model and dataset.}
\label{tab:exp_interfaces_seq}
\end{table}

%% file: contents/tables/exp_seq_pop.tex
\begin{table}[!htbp]
\centering
\footnotesize
\setlength{\tabcolsep}{4pt}
\begin{tabular}{@{}llrrr@{}}
\toprule
Titles & Negatives & NDCG@5 & $\Delta$ & Lift \\
\midrule
\multicolumn{5}{@{}l}{\textit{ML-1M}} \\
Shown & Uniform & 45.3 & -- & $-$2.9 \\
 & Popular & 31.8 & $-$13.5 & +10.3 \\
Hidden & Uniform & 29.9 & $-$15.4 & $-$29.3 \\
 & Popular$^\dagger$ & 31.3 & +1.4 & $-$6.0 \\
\midrule
\multicolumn{5}{@{}l}{\textit{Amazon}} \\
Shown & Uniform & 51.2 & -- & $-$16.4 \\
 & Popular & 45.4 & $-$5.8 & +2.3 \\
Hidden & Uniform & 45.2 & $-$6.0 & $-$20.5 \\
 & Popular$^\dagger$ & 39.0 & $-$6.2 & +1.0 \\
\bottomrule
\end{tabular}
\caption{Popularity and titles on the sequential datasets (JevK5 Score, all evaluated users). $\Delta$: paired change in NDCG@5 against titles shown with uniform negatives ($^\dagger$: against hidden titles with uniform negatives); \ns{gray}: 95\% CI includes 0. Lift: popularity percentile of the top pick minus that of the target. All $\times$100.}
\label{tab:exp_seq_pop}
\end{table}

%% file: contents/tables/exp_seq_profile.tex
\begin{table}[!htbp]
\centering
\footnotesize
\setlength{\tabcolsep}{3pt}
\begin{tabular}{@{}lrrr@{}}
\toprule
Input & NDCG@5 & $\Delta$ & 95\% CI \\
\midrule
Raw history & 45.3 & -- & -- \\
Qwen profile & 36.2 & $-$9.1 & [$-$10.2, $-$8.0] \\
Profile + 10 recent & 37.4 & $-$7.9 & [$-$8.9, $-$6.7] \\
\bottomrule
\end{tabular}
\caption{Raw 50-item history vs.\ an LLM-written profile on ML-1M (JevK5 Score, 6,040 users). $\Delta$: paired change in NDCG@5 ($\times$100) against the raw history, with its 95\% CI.}
\label{tab:exp_seq_profile}
\end{table}

%% file: contents/tables/exp_explain.tex
\begin{table}[!htbp]
\centering
\footnotesize
\setlength{\tabcolsep}{4pt}
\begin{tabular}{@{}lrr@{}}
\toprule
& ML-1M & ReDial \\
\midrule
\multicolumn{3}{@{}l}{\textit{Logistic fit of the Choice pick}} \\
\quad AUC & 0.860 & 0.873 \\
\quad Pseudo-$R^2$ & 0.228 & 0.256 \\
\quad Coef.: preference match & 4.46 & 1.21 \\
\quad Coef.: similarity & 10.54 & 6.24 \\
\quad Coef.: popularity & 0.82 & $-$0.24 \\
\midrule
\multicolumn{3}{@{}l}{\textit{Removing the genre field}} \\
\quad Hit@1, with genres & 14.0 & 28.5 \\
\quad Hit@1, without genres & 8.2 & 27.4 \\
\quad Spearman, genre vs.\ drop & 0.30 & 0.11 \\
\quad Candidates & 120,800 & 94,180 \\
\bottomrule
\end{tabular}
\caption{Explaining JevK5's Choice from three Noul statements per candidate (preference match, similarity, popularity; see the text): logistic fit, and the effect of removing the genre field from every description. Spearman: correlation between a candidate's genre-match probability and the drop in its Choice probability.}
\label{tab:exp_explain}
\end{table}

%% file: contents/tables/exp_seq_position.tex
\begin{table}[!htbp]
\centering
\footnotesize
\setlength{\tabcolsep}{3pt}
\begin{tabular}{@{}lrrrr@{}}
\toprule
& \multicolumn{2}{c}{ML-1M} & \multicolumn{2}{c}{Amazon} \\
\cmidrule(lr){2-3}\cmidrule(l){4-5}
History items & 5 & 50 & 5 & 50 \\
\midrule
\multicolumn{5}{@{}l}{\textit{(a) First-listed candidate ranked first (\%)}} \\
\quad Choice & 15.3 & 9.9 & 11.9 & 8.2 \\
\quad Noul & 5.6 & 4.7 & 6.1 & 5.4 \\
\quad Score & 5.8 & 4.7 & 5.6 & 4.5 \\
\midrule
\multicolumn{5}{@{}l}{\textit{(b) Choice Hit@1 by target position (50 items)}} \\
\quad Target at position 1 & \multicolumn{2}{c}{26.2} & \multicolumn{2}{c}{32.4} \\
\quad Target at position 5 & \multicolumn{2}{c}{25.5} & \multicolumn{2}{c}{30.6} \\
\quad Target at position 10 & \multicolumn{2}{c}{14.2} & \multicolumn{2}{c}{22.2} \\
\quad Target at position 15 & \multicolumn{2}{c}{10.5} & \multicolumn{2}{c}{22.5} \\
\quad Target at position 20 & \multicolumn{2}{c}{19.0} & \multicolumn{2}{c}{35.4} \\
\midrule
\multicolumn{5}{@{}l}{\textit{(c) Choice under reordering (50 items)}} \\
\quad Sym.\ KL, 10 shuffles & \multicolumn{2}{c}{0.413} & \multicolumn{2}{c}{0.319} \\
\bottomrule
\end{tabular}
\caption{Candidate position bias of JevK5 on 1,000 users with $\geq$50 interactions per dataset. (a) Candidates are in random order, so an unbiased ranker puts the first-listed one on top 5\% of the time. (b) The target is moved to one fixed position. (c) Mean symmetric KL divergence between the Choice distributions of 10 random orders of the same candidates.}
\label{tab:exp_seq_position}
\end{table}

%% file: contents/tables/exp_seq_recency.tex
\begin{table}[!htbp]
\centering
\footnotesize
\setlength{\tabcolsep}{4pt}
\begin{tabular}{@{}lrr@{}}
\toprule
Most similar item moved to & ML-1M & Amazon \\
\midrule
Unchanged (NDCG@5) & 42.9 & 50.3 \\
\midrule
Oldest position & +8.1 & +3.0 \\
Middle & \ns{0.0} & \ns{$-$0.1} \\
Newest position & +1.1 & \ns{+0.6} \\
\bottomrule
\end{tabular}
\caption{Which history position JevK5 Score uses: paired change in NDCG@5 ($\times$100) when the history item most similar to the target is moved within the 50-item history; \ns{gray}: 95\% CI includes 0. 1,000 users with $\geq$50 interactions per dataset.}
\label{tab:exp_seq_recency}
\end{table}

%% file: contents/tables/exp_seq_order.tex
\begin{table}[!htbp]
\centering
\footnotesize
\setlength{\tabcolsep}{4pt}
\begin{tabular}{@{}lrrrr@{}}
\toprule
Change & JevK5 & SASRec & BM25 & Qwen \\
\midrule
\multicolumn{5}{@{}l}{\textit{ML-1M}} \\
Unchanged & 42.9 & 74.9 & 24.2 & 37.0 \\
Shuffle 10\% & \ns{+0.5} & $-$0.7 & \ns{0.0} & $-$1.8 \\
Shuffle 50\% & +2.1 & $-$8.2 & \ns{0.0} & \ns{$-$0.1} \\
Shuffle 100\% & +1.7 & $-$16.7 & \ns{0.0} & \ns{+1.8} \\
Reverse & +6.7 & $-$30.2 & \ns{0.0} & +5.1 \\
Replace 10\% & \ns{+0.2} & $-$1.6 & \ns{+0.3} & $-$2.3 \\
Replace 50\% & $-$3.4 & $-$20.0 & $-$3.1 & $-$5.8 \\
Replace 100\% & $-$14.1 & $-$59.3 & $-$11.7 & $-$17.9 \\
\midrule
\multicolumn{5}{@{}l}{\textit{Amazon}} \\
Unchanged & 50.3 & 74.9 & 26.4 & 40.8 \\
Shuffle 10\% & \ns{+0.2} & \ns{$-$0.2} & \ns{0.0} & \ns{$-$0.8} \\
Shuffle 50\% & \ns{+0.5} & $-$3.5 & \ns{0.0} & \ns{$-$0.8} \\
Shuffle 100\% & \ns{+1.0} & $-$6.9 & \ns{0.0} & \ns{$-$0.1} \\
Reverse & +2.3 & $-$9.3 & \ns{0.0} & \ns{$-$0.6} \\
Replace 10\% & \ns{$-$0.9} & $-$2.2 & $-$0.9 & \ns{$-$1.9} \\
Replace 50\% & $-$10.5 & $-$16.7 & $-$5.1 & $-$12.3 \\
Replace 100\% & $-$31.3 & $-$46.1 & $-$11.5 & $-$24.2 \\
\bottomrule
\end{tabular}
\caption{Order and noise in the 50-item history: NDCG@5 of the unchanged history, then the paired change ($\times$100) under each change; \ns{gray}: 95\% CI includes 0. Shuffle $x$\%: a random $x$\% of the positions are permuted. Replace $x$\%: $x$\% of the items are replaced by random catalog items. JevK5 uses Score; Qwen is Qwen3.5-4B prompting. 1,000 users with $\geq$50 interactions per dataset.}
\label{tab:exp_seq_order}
\end{table}

%% file: contents/tables/exp_seq_length.tex
\begin{table}[!htbp]
\centering
\footnotesize
\setlength{\tabcolsep}{3pt}
\begin{tabular}{@{}lrrrr@{}}
\toprule
& \multicolumn{2}{c}{JevK5 Score} & \multicolumn{2}{c}{SASRec} \\
\cmidrule(lr){2-3}\cmidrule(l){4-5}
History items & ML-1M & Amazon & ML-1M & Amazon \\
\midrule
\multicolumn{5}{@{}l}{\textit{Users with $\geq$50 interactions}} \\
\quad 5 & 46.8 & 44.8 & 53.8 & 71.0 \\
\quad 10 & 46.6 & 46.7 & \ns{73.8} & 73.8 \\
\quad 20 & 47.1 & \ns{49.6} & \ns{75.0} & \ns{74.1} \\
\quad 30 & \ns{44.5} & \ns{51.3} & \ns{74.6} & \ns{74.6} \\
\quad 40 & \ns{43.1} & \ns{51.3} & \ns{74.9} & \ns{74.5} \\
\quad 50 & 42.9 & 50.3 & 74.9 & 74.9 \\
\midrule
\multicolumn{5}{@{}l}{\textit{Users with $\geq$200 interactions}} \\
\quad 50 & 38.5 & 48.0 & 70.4 & 73.7 \\
\quad 100 & \ns{38.1} & \ns{48.8} & \ns{70.4} & \ns{73.7} \\
\quad 150 & \ns{37.1} & \ns{47.5} & \ns{70.4} & \ns{73.7} \\
\quad 200 & \ns{37.7} & \ns{47.5} & \ns{70.4} & \ns{73.7} \\
\bottomrule
\end{tabular}
\caption{NDCG@5 ($\times$100) with the most recent $k$ history items. \ns{Gray}: not significantly different from $k=50$ on the same users (paired 95\% CI includes 0). Users: 1,000 per dataset ($\geq$50) and 1,589 / 474 ($\geq$200). SASRec reads at most 50 items, so its $\geq$200 rows are constant.}
\label{tab:exp_seq_length}
\end{table}

%% file: contents/tables/exp_seq_cross_full.tex
\begin{table}[!htbp]
\centering
\footnotesize
\setlength{\tabcolsep}{3pt}
\begin{tabular}{@{}lrrrr@{}}
\toprule
& \multicolumn{2}{c}{Books$\to$Movies} & \multicolumn{2}{c}{Books$\to$CDs} \\
\cmidrule(lr){2-3}\cmidrule(l){4-5}
Negatives & Uniform & Popular & Uniform & Popular \\
\midrule
\multicolumn{5}{@{}l}{\textit{NDCG@5}} \\
\quad JevK5 & 30.7 & \textbf{28.3} & 20.9 & 18.4 \\
\quad Qwen & 25.8 & 23.9 & 18.8 & \textbf{18.8} \\
\quad Pop & \textbf{61.2} & 24.1 & \textbf{42.3} & 18.7 \\
\midrule
\multicolumn{5}{@{}l}{\textit{Hit@1}} \\
\quad JevK5 & 16.0 & \textbf{14.0} & 8.5 & 7.0 \\
\quad Qwen & 12.7 & 10.8 & 7.3 & \textbf{7.8} \\
\quad Pop & \textbf{43.5} & 9.8 & \textbf{24.5} & 7.2 \\
\bottomrule
\end{tabular}
\caption{Cross-domain recommendation ($\times$100), NDCG@5 and Hit@1: the history comes from Amazon Books and the candidates from Movies \& TV or CDs \& Vinyl, with uniformly or popularity-sampled negatives, on 2,000 overlapping users per pair. JevK5 uses Score; Qwen is Qwen3.5-4B prompting. Bold: best method per column.}
\label{tab:exp_seq_cross_full}
\end{table}

%% file: contents/tables/exp_datasets_conv.tex
\begin{table}[!htbp]
\centering
\footnotesize
\setlength{\tabcolsep}{4pt}
\begin{tabular}{@{}lrrr@{}}
\toprule
Dataset & Dialogues & Items & Evaluated \\
\midrule
ReDial & 11,257 & 6,281 & 4,709 \\
Reddit-Movie & 85,052 & 7,413 & 4,000 of 19,630 \\
INSPIRED & 916 & 1,472 & 252 \\
\bottomrule
\end{tabular}
\caption{Conversational datasets. An evaluated instance is one recommended movie in one system turn.}
\label{tab:exp_datasets_conv}
\end{table}

%% file: contents/tables/exp_interfaces_conv.tex
\begin{table}[!htbp]
\centering
\footnotesize
\setlength{\tabcolsep}{4pt}
\renewcommand{\arraystretch}{1.15}
\begin{tabular}{@{}c@{\hspace{2pt}}l*{3}{r}@{}}
\toprule
\multicolumn{2}{@{}l}{Interface} & ReDial & Reddit & Inspired \\
\midrule
\multicolumn{5}{c}{NDCG@10} \\
\midrule
\multirow{3}{*}{\rotatebox[origin=c]{90}{\scriptsize JevK5}} & Choice & 67.1 & \textbf{61.9} & 63.4 \\
 & Noul & 67.7 & 61.3 & 64.5 \\
 & Score & \textbf{69.1} & 60.9 & \textbf{65.2} \\
\cmidrule(l){2-5}
\multirow{3}{*}{\rotatebox[origin=c]{90}{\scriptsize Winnow-E4B}} & Choice & 67.8 & 60.3 & 63.9 \\
 & Noul & 68.2 & \textbf{63.1} & 63.7 \\
 & Score & \textbf{68.4} & 61.7 & \textbf{64.8} \\
\cmidrule(l){2-5}
\multirow{3}{*}{\rotatebox[origin=c]{90}{\scriptsize OpenJev}} & Choice & 73.9 & \textbf{70.9} & \textbf{72.1} \\
 & Noul & 73.0 & 68.7 & 66.6 \\
 & Score & \textbf{74.2} & 69.6 & 69.8 \\
\midrule
\multicolumn{5}{c}{NDCG@1 (= Hit@1)} \\
\midrule
\multirow{3}{*}{\rotatebox[origin=c]{90}{\scriptsize JevK5}} & Choice & 46.4 & \textbf{41.0} & 41.3 \\
 & Noul & 47.2 & 39.7 & 40.5 \\
 & Score & \textbf{48.1} & 39.2 & \textbf{42.5} \\
\cmidrule(l){2-5}
\multirow{3}{*}{\rotatebox[origin=c]{90}{\scriptsize Winnow-E4B}} & Choice & 48.3 & 39.9 & \textbf{42.1} \\
 & Noul & \textbf{48.8} & \textbf{42.4} & \textbf{42.1} \\
 & Score & 48.3 & 40.6 & \textbf{42.1} \\
\cmidrule(l){2-5}
\multirow{3}{*}{\rotatebox[origin=c]{90}{\scriptsize OpenJev}} & Choice & 54.3 & \textbf{51.1} & 52.0 \\
 & Noul & 54.2 & 48.4 & 48.4 \\
 & Score & \textbf{55.4} & 49.4 & \textbf{52.8} \\
\bottomrule
\end{tabular}
\caption{The three interfaces of each Large Decision Model on the conversational datasets ($\times$100). Bold: best interface per model and dataset.}
\label{tab:exp_interfaces_conv}
\end{table}

%% file: contents/tables/exp_speed.tex
\begin{table}[!htbp]
\centering
\footnotesize
\setlength{\tabcolsep}{3pt}
\begin{tabular}{@{}lrrrrr@{}}
\toprule
& & \multicolumn{2}{c}{ML-1M} & \multicolumn{2}{c}{ReDial} \\
\cmidrule(lr){3-4}\cmidrule(l){5-6}
Method & Q & p50 & p95 & p50 & p95 \\
\midrule
\multicolumn{6}{@{}l}{\textit{Trained and text-only}} \\
SASRec & -- & 2.0 & 2.0 & 1.9 & 2.0 \\
BM25 & -- & 2.5 & 2.8 & 0.9 & 2.2 \\
bge-base & -- & 11 & 12 & 9.5 & 9.9 \\
\midrule
\multicolumn{6}{@{}l}{\textit{LLM prompting}} \\
Qwen3.5-4B & -- & 8,870 & 28,865 & 1,303 & 14,259 \\
\midrule
\multicolumn{6}{@{}l}{\textit{JevK5}} \\
Choice & 1 & 238 & 303 & 95 & 123 \\
Noul & 20 & 1,356 & 1,362 & 436 & 560 \\
Score & 20 & 1,363 & 1,367 & 465 & 783 \\
\midrule
\multicolumn{6}{@{}l}{\textit{Winnow-E4B}} \\
Choice & 1 & 184 & 200 & 95 & 118 \\
Noul & 20 & 355 & 384 & 257 & 277 \\
Score & 20 & 415 & 426 & 309 & 335 \\
\midrule
\multicolumn{6}{@{}l}{\textit{OpenJev}} \\
Choice & 1 & 386 & 408 & 149 & 197 \\
Noul & 20 & 4,959 & 5,213 & 1,085 & 2,027 \\
Score & 20 & 5,199 & 5,402 & 1,291 & 2,265 \\
\bottomrule
\end{tabular}
\caption{Time to rank 20 candidates, in milliseconds (median p50 and 95th percentile p95), one request at a time on 200 instances per dataset. Q: questions per ranking. Qwen3.5-4B writes on average 1,449 (ML-1M) and 431 (ReDial) output tokens per ranking; the Large Decision Models write none.}
\label{tab:exp_speed}
\end{table}

%% file: contents/tables/exp_conv_pop.tex
\begin{table}[!htbp]
\centering
\footnotesize
\setlength{\tabcolsep}{4pt}
\begin{tabular}{@{}llrrr@{}}
\toprule
Titles & Negatives & NDCG@5 & $\Delta$ & Lift \\
\midrule
Shown & Uniform & 65.6 & -- & $-$7.1 \\
 & Popular & 56.9 & $-$8.7 & +6.4 \\
Hidden & Uniform & 49.3 & $-$16.3 & $-$21.4 \\
 & Popular$^\dagger$ & 47.9 & $-$1.5 & +0.3 \\
\bottomrule
\end{tabular}
\caption{Popularity and titles on ReDial (JevK5 Score, 4,709 instances); columns as in Table~\ref{tab:exp_seq_pop}. Popularity counts mentions in the training dialogues; hidden titles use LLM-written descriptions.}
\label{tab:exp_conv_pop}
\end{table}

%% file: contents/tables/exp_conv_summary.tex
\begin{table}[!htbp]
\centering
\footnotesize
\setlength{\tabcolsep}{3pt}
\begin{tabular}{@{}lrrr@{}}
\toprule
Input & NDCG@5 & $\Delta$ & 95\% CI \\
\midrule
Full dialogue & 65.6 & -- & -- \\
Qwen summary & 58.3 & $-$7.3 & [$-$8.2, $-$6.3] \\
Summary + 2 turns & 59.1 & $-$6.5 & [$-$7.3, $-$5.6] \\
\bottomrule
\end{tabular}
\caption{Full dialogue vs.\ an LLM-written summary on ReDial (JevK5 Score, 4,709 instances). $\Delta$: paired change in NDCG@5 ($\times$100) against the full dialogue, with its 95\% CI.}
\label{tab:exp_conv_summary}
\end{table}

%% file: contents/tables/exp_conv_mentions.tex
\begin{table}[!htbp]
\centering
\footnotesize
\setlength{\tabcolsep}{3pt}
\begin{tabular}{@{}lrrr@{}}
\toprule
Dialogue & NDCG@5 & $\Delta$ & 95\% CI \\
\midrule
Original & 67.1 & -- & -- \\
Mentions swapped & 66.4 & \ns{$-$0.7} & [$-$1.3, 0.0] \\
Mentions only & 62.5 & $-$4.6 & [$-$5.8, $-$3.3] \\
Mentions removed & 56.7 & $-$10.3 & [$-$11.4, $-$9.3] \\
Random mentions & 54.0 & $-$13.1 & [$-$14.2, $-$12.0] \\
\bottomrule
\end{tabular}
\caption{Movie mentions vs.\ the surrounding words on ReDial dialogues whose mentions can all be located (JevK5 Score, 3,518 instances). Mentions swapped: among their positions; mentions only: all other words removed; mentions removed: words kept; random mentions: replaced by random movies. $\Delta$: paired change in NDCG@5 ($\times$100) against the original.}
\label{tab:exp_conv_mentions}
\end{table}

%% file: contents/tables/exp_conv_position.tex
\begin{table}[!htbp]
\centering
\footnotesize
\setlength{\tabcolsep}{4pt}
\begin{tabular}{@{}lrr@{}}
\toprule
Context & Last turn & All turns \\
\midrule
\multicolumn{3}{@{}l}{\textit{(a) First-listed candidate ranked first (\%)}} \\
\quad Choice & 19.3 & 10.6 \\
\quad Noul & 4.5 & 4.4 \\
\quad Score & 4.2 & 4.2 \\
\midrule
\multicolumn{3}{@{}l}{\textit{(b) Choice Hit@1 by target position (all turns)}} \\
\quad Target at position 1 & \multicolumn{2}{c}{52.6} \\
\quad Target at position 5 & \multicolumn{2}{c}{45.0} \\
\quad Target at position 10 & \multicolumn{2}{c}{40.1} \\
\quad Target at position 15 & \multicolumn{2}{c}{41.3} \\
\quad Target at position 20 & \multicolumn{2}{c}{45.3} \\
\midrule
\multicolumn{3}{@{}l}{\textit{(c) Choice under reordering (all turns)}} \\
\quad Sym.\ KL, 10 shuffles & \multicolumn{2}{c}{0.338} \\
\bottomrule
\end{tabular}
\caption{Candidate position bias of JevK5 on ReDial (4,709 instances); same measurements as Table~\ref{tab:exp_seq_position}. Chance level in (a) is 5\%.}
\label{tab:exp_conv_position}
\end{table}

%% file: contents/tables/exp_conv_length.tex
\begin{table}[!htbp]
\centering
\footnotesize
\setlength{\tabcolsep}{3pt}
\begin{tabular}{@{}lrrr@{}}
\toprule
Context & NDCG@5 & $\Delta$ & 95\% CI \\
\midrule
All turns & 66.7 & -- & -- \\
Last 6 turns & 65.2 & $-$1.5 & [$-$2.1, $-$0.8] \\
Last 4 turns & 63.3 & $-$3.4 & [$-$4.4, $-$2.3] \\
Last 2 turns & 55.1 & $-$11.6 & [$-$13.2, $-$10.2] \\
Last turn & 42.5 & $-$24.2 & [$-$26.2, $-$22.4] \\
\bottomrule
\end{tabular}
\caption{Dialogue length on ReDial dialogues with $\geq$6 turns before the recommendation (JevK5 Score, 2,105 instances). $\Delta$: paired change in NDCG@5 ($\times$100) against all turns.}
\label{tab:exp_conv_length}
\end{table}

%% file: contents/tables/exp_conv_negation.tex
\begin{table}[!htbp]
\centering
\footnotesize
\setlength{\tabcolsep}{3pt}
\begin{tabular}{@{}p{2.2cm}rrrrrr@{}}
\toprule
 & \multicolumn{2}{c}{All} & \multicolumn{2}{c}{Genre} & \multicolumn{2}{c}{Movie} \\
\cmidrule(lr){2-3}\cmidrule(lr){4-5}\cmidrule(l){6-7}
Dislike sentence & w/o & with & w/o & with & w/o & with \\
\midrule
Unwanted items in top 5 (\%) & 34.7 & 22.8 & 24.4 & 12.6 & 38.0 & 26.0 \\
Dialogues with any unwanted item in top 5 (\%) & 85.7 & 69.1 & 73.3 & 50.5 & 89.6 & 74.9 \\
Target NDCG@5 & 56.7 & 40.3 & 54.5 & 24.8 & 57.4 & 45.2 \\
Noul $p$(user does not want X) (\%) & 46.6 & 86.4 & 43.6 & 86.3 & 47.6 & 86.5 \\
Noul AUC, with vs.\ without & \multicolumn{2}{c}{0.963} & \multicolumn{2}{c}{0.988} & \multicolumn{2}{c}{0.957} \\
Dialogues & \multicolumn{2}{c}{440} & \multicolumn{2}{c}{105} & \multicolumn{2}{c}{335} \\
\bottomrule
\end{tabular}
\caption{Stated dislikes on ReDial (JevK5 Score). One sentence such as ``I don't want horror movies'' (Genre) or ``nothing like \emph{American Pie}'' (Movie) is added to the last user turn, and five candidates that match the dislike join each list (25 candidates). w/o: the same dialogues and candidates without the sentence.}
\label{tab:exp_conv_negation}
\end{table}

%% file: contents/tables/exp_gen_tiger.tex
\begin{table}[!htbp]
\centering
\footnotesize
\setlength{\tabcolsep}{4pt}
\begin{tabular}{@{}lrr@{}}
\toprule
& ML-1M & Amazon \\
\midrule
Items & 3,706 & 58,991 \\
Code collisions (\%) & 0.05 & 4.69 \\
Test users & 6,040 & 281,183 \\
\midrule
\multicolumn{3}{@{}l}{\textit{Full catalog}} \\
\quad Recall@10 & 22.9 & 13.5 \\
\quad NDCG@10 & 12.8 & 10.6 \\
\midrule
\multicolumn{3}{@{}l}{\textit{20 candidates, NDCG@10}} \\
\quad TIGER & 80.1 & 75.2 \\
\quad SASRec & 81.0 & 82.2 \\
\bottomrule
\end{tabular}
\caption{The TIGER generator. Code collisions: share of items whose three codes collide with another item (separated by an extra code). Full catalog: the 20-beam ranked against all items. 20 candidates: the main benchmark of Table~\ref{tab:exp_main}. Metrics $\times$100.}
\label{tab:exp_gen_tiger}
\end{table}

%% file: contents/tables/exp_gen_coverage.tex
\begin{table}[!htbp]
\centering
\footnotesize
\setlength{\tabcolsep}{3pt}
\begin{tabular}{@{}lrrrr@{}}
\toprule
Candidates & In list (\%) & Group & List & $n$ \\
\midrule
\multicolumn{5}{@{}l}{\textit{ML-1M}} \\
Prefix, $\ell = 1$ & 10.1 & 18.7 & 15.4 & 610 \\
Prefix, $\ell = 2$ & 5.3 & 1.2 & 1.1 & 320 \\
Prefix, $\ell = 3$ & 5.2 & 1.0 & 1.0 & 314 \\
SASRec top 20 & 38.1 & 20.0 & 20.0 & 2,304 \\
\midrule
\multicolumn{5}{@{}l}{\textit{Amazon}} \\
Prefix, $\ell = 1$ & 9.9 & 274.5 & 20.0 & 1,123 \\
Prefix, $\ell = 2$ & 8.5 & 5.8 & 3.4 & 959 \\
Prefix, $\ell = 3$ & 8.1 & 1.2 & 1.1 & 919 \\
SASRec top 20 & 19.5 & 20.0 & 20.0 & 2,214 \\
\bottomrule
\end{tabular}
\caption{Candidate lists after a generator. In list: share of test users whose target is among the candidates; Group: mean number of items under TIGER's decoded prefix; List: mean number of candidates given to JevK5 (at most 20); $n$: users with the target in the list, on which Table~\ref{tab:exp_gen_prefix} is computed.}
\label{tab:exp_gen_coverage}
\end{table}

%% file: contents/tables/exp_gen_prefix.tex
\begin{table}[!htbp]
\centering
\footnotesize
\setlength{\tabcolsep}{4pt}
\begin{tabular}{@{}lrrr@{}}
\toprule
Candidates & Gen. & JevK5 & $\Delta$ \\
\midrule
\multicolumn{4}{@{}l}{\textit{ML-1M, NDCG@5}} \\
Prefix, $\ell = 1$ & 68.7 & 53.4 & $-$15.2 \\
Prefix, $\ell = 2$ & 99.1 & 98.7 & \ns{$-$0.3} \\
Prefix, $\ell = 3$ & 100.0 & 100.0 & \ns{0.0} \\
SASRec top 20 & 34.3 & 24.0 & $-$10.2 \\
\midrule
\multicolumn{4}{@{}l}{\textit{ML-1M, Hit@1}} \\
Prefix, $\ell = 1$ & 47.4 & 25.6 & $-$21.8 \\
Prefix, $\ell = 2$ & 97.5 & 96.6 & \ns{$-$0.9} \\
Prefix, $\ell = 3$ & 100.0 & 100.0 & \ns{0.0} \\
SASRec top 20 & 17.2 & 9.2 & $-$8.1 \\
\midrule
\multicolumn{4}{@{}l}{\textit{Amazon, NDCG@5}} \\
Prefix, $\ell = 1$ & 63.3 & 66.8 & +3.5 \\
Prefix, $\ell = 2$ & 95.1 & 84.7 & $-$10.4 \\
Prefix, $\ell = 3$ & 99.5 & 98.4 & $-$1.0 \\
SASRec top 20 & 55.6 & 41.0 & $-$14.7 \\
\midrule
\multicolumn{4}{@{}l}{\textit{Amazon, Hit@1}} \\
Prefix, $\ell = 1$ & 38.2 & 46.5 & +8.3 \\
Prefix, $\ell = 2$ & 90.4 & 65.3 & $-$25.1 \\
Prefix, $\ell = 3$ & 98.8 & 96.2 & $-$2.6 \\
SASRec top 20 & 44.2 & 20.9 & $-$23.3 \\
\bottomrule
\end{tabular}
\caption{Letting the generator narrow down and JevK5 Choice decide ($\times$100), on the users of Table~\ref{tab:exp_gen_coverage}. Gen.: the generator's own order (TIGER, or SASRec for the SASRec row). $\Delta$: JevK5 minus Gen., \ns{gray} when the paired 95\% CI includes 0.}
\label{tab:exp_gen_prefix}
\end{table}

%% file: contents/tables/exp_gen_beam.tex
\begin{table}[!htbp]
\centering
\footnotesize
\setlength{\tabcolsep}{4pt}
\begin{tabular}{@{}lrrr@{}}
\toprule
Re-ranker & N@5 all & N@5 rec. & H@1 rec. \\
\midrule
\multicolumn{4}{@{}l}{\textit{ML-1M (recall 31.9\%, $n = 1,927$)}} \\
TIGER beam score & 10.4 & 32.7 & 16.3 \\
Qwen & 8.7 & 27.3 & 14.4 \\
JevK5 Choice & 8.2 & 25.7 & 9.5 \\
\quad JevK5 $-$ TIGER & & $-$7.0 & $-$6.7 \\
\quad Qwen $-$ TIGER & & $-$5.4 & \ns{$-$1.9} \\
\quad JevK5 $-$ Qwen & & \ns{$-$1.6} & $-$4.8 \\
\midrule
\multicolumn{4}{@{}l}{\textit{Amazon (recall 15.7\%, $n = 1,776$)}} \\
TIGER beam score & 9.6 & 61.3 & 51.1 \\
Qwen & 6.6 & 42.1 & 26.7 \\
JevK5 Choice & 7.2 & 45.8 & 26.4 \\
\quad JevK5 $-$ TIGER & & $-$15.5 & $-$24.7 \\
\quad Qwen $-$ TIGER & & $-$19.2 & $-$24.4 \\
\quad JevK5 $-$ Qwen & & +3.8 & \ns{$-$0.3} \\
\bottomrule
\end{tabular}
\caption{Re-ranking TIGER's top-20 beam ($\times$100). Recall: share of test users whose target is in the beam. all: every test user, with a miss counted as 0; rec.: only users whose target is in the beam. Indented rows: paired differences on the recalled users, \ns{gray} when the 95\% CI includes 0.}
\label{tab:exp_gen_beam}
\end{table}

%% file: contents/tables/exp_gen_conf.tex
\begin{table}[!htbp]
\centering
\footnotesize
\setlength{\tabcolsep}{3pt}
\begin{tabular}{@{}lrrrrr@{}}
\toprule
Candidates & $n$ & Hit@1 & AUC & ECE & Gate \\
\midrule
\multicolumn{6}{@{}l}{\textit{ML-1M}} \\
Random & 6,040 & 19.4 & 0.66 & 0.098 & -- \\
Prefix, $\ell = 1$ & 610 & 25.6 & 0.56 & 0.061 & \ns{0.0} \\
Prefix, $\ell = 2$ & 38 & 71.1 & 0.63 & 0.050 & \ns{0.0} \\
Prefix, $\ell = 3$ & -- & -- & -- & -- & -- \\
TIGER beam & 1,927 & 9.5 & 0.56 & 0.165 & \ns{$-$0.6} \\
\midrule
\multicolumn{6}{@{}l}{\textit{Amazon}} \\
Random & 11,332 & 33.0 & 0.79 & 0.010 & -- \\
Prefix, $\ell = 1$ & 1,123 & 46.5 & 0.74 & 0.089 & +6.5 \\
Prefix, $\ell = 2$ & 773 & 56.9 & 0.68 & 0.066 & \ns{+0.1} \\
Prefix, $\ell = 3$ & 63 & 44.4 & 0.65 & 0.322 & \ns{+0.4} \\
TIGER beam & 1,776 & 26.4 & 0.69 & 0.080 & \ns{$-$0.1} \\
\bottomrule
\end{tabular}
\caption{Confidence of JevK5 Choice on random vs.\ generator-chosen candidates. AUC: how well the top probability separates correct from wrong top picks (AUROC); ECE: its expected calibration error. Lists with a single candidate are excluded. Gate: NDCG@5 ($\times$100) of the confidence gate minus the generator's own order on the held-out half, \ns{gray} when the paired 95\% CI includes 0.}
\label{tab:exp_gen_conf}
\end{table}

%% file: contents/tables/benchmark_placement.tex
\begin{table*}[!t]
\centering
\input{contents/exhibits/benchmark}
\end{table*}

%% file: contents/exhibits/benchmark.tex
\centering
\small
\setlength{\tabcolsep}{2.1pt}
\begin{tabular}{@{}lr*{10}{r}@{}}
\toprule
 & & \multicolumn{4}{c}{Trained on target dataset} & \multicolumn{6}{c}{Zero-shot} \\
\cmidrule(lr){3-6}\cmidrule(lr){7-12}
Dataset & $K$ & Pop & BPRMF & SASRec & BERT4Rec & BM25 & Prompt & JevK5 & Winnow & OpenJev & Random \\
\midrule
\multirow{4}{*}{ML-1M} & 1 & 25.08 & 40.79 & 63.97 & 65.38 & 9.16 & 12.76 & 22.60 & 21.74 & \textbf{36.57} & 5.00 \\
 & 5 & 46.76 & 64.03 & 77.81 & 78.75 & 18.98 & 26.70 & 41.81 & 40.10 & \textbf{57.32} & 14.74 \\
 & 10 & 53.74 & 67.77 & 80.16 & 80.96 & 26.70 & 33.14 & 48.65 & 47.20 & \textbf{62.13} & 22.72 \\
 & 20 & 56.77 & 68.85 & 81.06 & 81.84 & 38.34 & 43.15 & 53.43 & 52.44 & \textbf{64.51} & 35.20 \\
\midrule
\multirow{4}{*}{Beauty} & 1 & 25.57 & 24.92 & 27.73 & 25.95 & 20.93 & 14.55 & 14.52 & 19.07 & \textbf{23.73} & 5.00 \\
 & 5 & 41.71 & 39.73 & 44.80 & 43.30 & 35.33 & 28.95 & 31.07 & 35.54 & \textbf{40.10} & 14.74 \\
 & 10 & 46.78 & 45.42 & 51.01 & 49.81 & 41.94 & 36.18 & 39.07 & 42.88 & \textbf{46.92} & 22.72 \\
 & 20 & 53.58 & 52.70 & 56.13 & 54.87 & 49.49 & 44.93 & 46.12 & 49.35 & \textbf{52.75} & 35.20 \\
\midrule
\multirow{4}{*}{ReDial} & 1 & 33.71 & n/a & 37.77 & 29.87 & 8.71 & 30.82 & 47.66 & 48.47 & \textbf{53.87} & 5.00 \\
 & 5 & 57.09 & n/a & 50.58 & 46.53 & 18.34 & 47.33 & 65.43 & 65.05 & \textbf{69.43} & 14.74 \\
 & 10 & 60.42 & n/a & 54.85 & 51.26 & 26.11 & 51.97 & 68.54 & 68.45 & \textbf{72.45} & 22.72 \\
 & 20 & 63.60 & n/a & 60.96 & 57.22 & 37.97 & 58.00 & 70.93 & 71.01 & \textbf{74.43} & 35.20 \\
\midrule
\multirow{4}{*}{Reddit-Movie} & 1 & 20.31 & n/a & 22.45 & 16.52 & 7.60 & 32.66 & 40.11 & 42.79 & \textbf{50.19} & 5.00 \\
 & 5 & 38.25 & n/a & 37.97 & 31.30 & 17.20 & 50.54 & 56.63 & 58.79 & \textbf{65.80} & 14.74 \\
 & 10 & 44.75 & n/a & 44.04 & 38.52 & 24.96 & 54.87 & 61.52 & 63.35 & \textbf{69.47} & 22.72 \\
 & 20 & 50.97 & n/a & 51.17 & 46.48 & 37.06 & 60.11 & 64.97 & 66.63 & \textbf{71.80} & 35.20 \\
\midrule
\multirow{4}{*}{INSPIRED} & 1 & 6.60 & n/a & 17.92 & 18.40 & 11.79 & 24.53 & 34.91 & 38.21 & \textbf{48.11} & 5.00 \\
 & 5 & 17.50 & n/a & 28.44 & 30.16 & 23.39 & 42.17 & 56.90 & 55.30 & \textbf{63.83} & 14.74 \\
 & 10 & 25.34 & n/a & 34.52 & 36.36 & 30.49 & 48.34 & 60.25 & 60.05 & \textbf{66.50} & 22.72 \\
 & 20 & 37.09 & n/a & 45.19 & 46.03 & 41.38 & 54.03 & 63.59 & 63.33 & \textbf{70.00} & 35.20 \\
\bottomrule
\end{tabular}
\caption{Ranking performance, NDCG@$K$ (\%), on the target and 19 randomly sampled negatives. Decision models use Score. Prompt denotes Qwen3.5-4B prompting; Winnow denotes Winnow-E4B. Bold marks the best zero-shot result in each row. BPRMF cannot score unseen dialogue users.}
\label{tab:rq1_full}
\label{tab:rq1}

%% file: contents/exhibits/interfaces.tex
\centering
\small
\setlength{\tabcolsep}{3pt}
\begin{tabular}{@{}llrrr@{}}
\toprule
Dataset & Model & Choice & Noul & Score \\
\midrule
\multirow{3}{*}{ML-1M} & JevK5 & 39.1 & 27.9 & \textbf{48.6} \\
 & Winnow-E4B & 29.5 & 27.5 & \textbf{47.2} \\
 & OpenJev & 59.7 & 42.0 & \textbf{62.1} \\
\midrule
\multirow{3}{*}{Beauty} & JevK5 & \textbf{41.0} & 38.7 & 39.1 \\
 & Winnow-E4B & 36.5 & 37.8 & \textbf{42.9} \\
 & OpenJev & \textbf{47.5} & 46.3 & 46.9 \\
\midrule
\multirow{3}{*}{ReDial} & JevK5 & 64.7 & 66.0 & \textbf{68.5} \\
 & Winnow-E4B & 65.8 & 66.2 & \textbf{68.4} \\
 & OpenJev & \textbf{73.5} & 69.1 & 72.5 \\
\midrule
\multirow{3}{*}{Reddit-Movie} & JevK5 & 60.8 & 61.1 & \textbf{61.5} \\
 & Winnow-E4B & 59.8 & \textbf{63.4} & \textbf{63.4} \\
 & OpenJev & \textbf{70.7} & 68.0 & 69.5 \\
\midrule
\multirow{3}{*}{INSPIRED} & JevK5 & 60.1 & \textbf{62.2} & 60.3 \\
 & Winnow-E4B & 59.6 & 58.8 & \textbf{60.0} \\
 & OpenJev & \textbf{70.1} & 64.9 & 66.5 \\
\bottomrule
\end{tabular}
\caption{NDCG@10 (\%) for the three decision interfaces. The best interface for each model and dataset is shown in bold.}
\label{tab:modes}

%% file: contents/tables/position_table.tex
\begin{table}[!htbp]
\centering
\small
\setlength{\tabcolsep}{3pt}
\begin{tabular}{@{}llrrr@{}}
\toprule
Model & Interface & ML-1M & Beauty & LastFM \\
\midrule
JevK5 & Choice & 8 / 5 & 5 / 2 & 31 / 44 \\
Winnow-E4B & Choice & 22 / 79 & 16 / 35 & 32 / 99 \\
OpenJev & Choice & 8 / 10 & 5 / 12 & 9 / 11 \\
\midrule
JevK5 & Score & 6 / 5 & 5 / 5 & 5 / 5 \\
Winnow-E4B & Score & 5 / 5 & 6 / 6 & 5 / 6 \\
OpenJev & Score & 4 / 5 & 5 / 6 & 5 / 5 \\
\bottomrule
\end{tabular}
\caption{First-listed candidate ranked first (\%): 5 / 50 history items. Chance is 5\%.}
\label{tab:position}
\end{table}

%% file: contents/layout/confidence_definitions.tex
\subsubsection{Probability Reliability}\label{sec:reliability_details}
For Choice, top is the largest candidate probability, margin is the difference between the largest two, and certainty is one minus entropy divided by the logarithm of the candidate count. Correctness means that the top-ranked candidate matches the recorded target. The pointwise rows retain the reported top, margin, and certainty summaries. Only Choice supplies a probability distribution over the candidate list, so ECE is reported only for Choice.

AUROC evaluates discrimination against the Hit@1 outcome, with 0.5 representing chance. Coverage is the retained fraction after sorting by margin. Expected calibration error (ECE) compares binned observed hit rates with Choice top probabilities. Tables~\ref{tab:rq5} and~\ref{tab:rq5_conv} report all three diagnostics.

%% file: contents/exhibits/calibration.tex
\includegraphics[width=\textwidth]{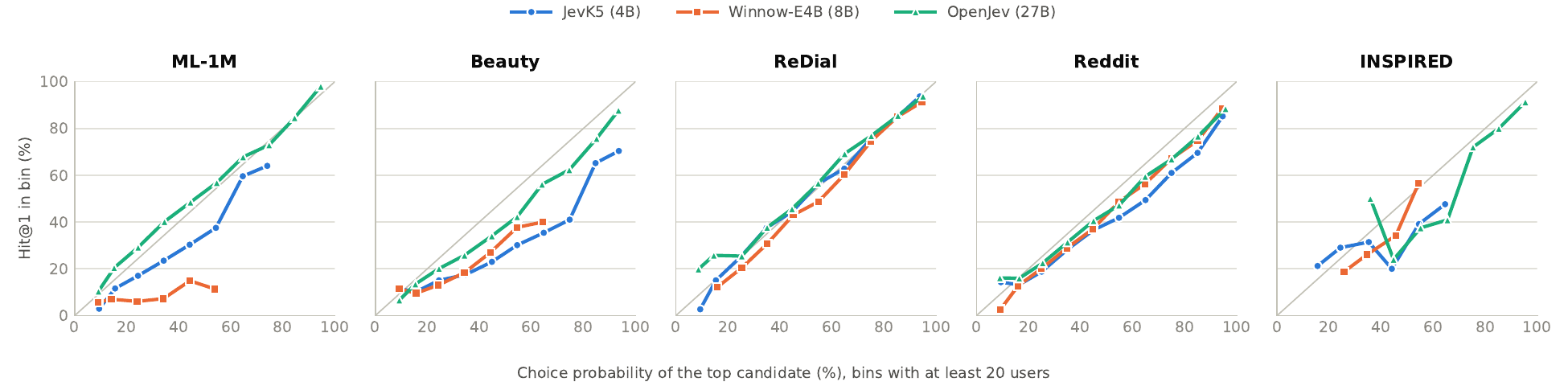}
\caption{Calibration of the Choice probability assigned to the top-ranked item. Each point shows the mean predicted probability and observed top-1 accuracy for a bin containing at least 20 instances. The diagonal indicates agreement between the two.}
\label{fig:rq5reliability}

%% file: contents/layout/context_paired.tex
\begin{figure*}[t]
\begin{minipage}{\textwidth}
\input{contents/layout/long_history_plot}
\input{contents/layout/history_grid}
\end{minipage}
\end{figure*}

\subsubsection{Context Length}\label{sec:context_details}
\begin{figure*}[t]
\centering
\input{contents/exhibits/history_length}
\end{figure*}
Section~\ref{sec:exp_seq_order} examines histories of 5 to 50 items on the ML-1M, Beauty, and LastFM subsets. Figure~\ref{fig:rq3} shows the curves. Table~\ref{tab:rq3} reports NDCG@1 and NDCG@5 for all settings.

\begin{figure*}[t]
\begin{minipage}{\textwidth}
\input{contents/layout/dialogue_grid}
\end{minipage}
\end{figure*}

\paragraph{Histories beyond 50 items}
We extend the shorter-history study to $n$ = 100, 150 and 200 on the users with at least 200 interactions, which leaves 355 users on ML-1M, 124 on Beauty and 784 on LastFM. The reference here is a SASRec trained with a 200-item window. Figure~\ref{fig:rq3long} shows the curves.

SASRec stays flat over the whole range, at about 69 on ML-1M, 87 on Beauty and 57 on LastFM. OpenJev in Score mode keeps improving on LastFM up to 200 items, from 28.8 at $n$=50 to 33.8 at $n$=200, and reaches a plateau after 50 items on ML-1M and after 100 on Beauty. The prompting baseline falls from 28.2 at $n$=5 to 21.5 at $n$=200 on ML-1M and stays near 20 on LastFM, providing no evidence of a gain for that prompting baseline on these cohorts.

\paragraph{Conversation length}
\begin{figure}[t]
\centering
\input{contents/exhibits/dialogue_length}
\end{figure}
Section~\ref{sec:exp_conv_position} compares the most recent 1, 2, 4, and 6 dialogue turns with the full conversation. The evaluation subsets contain 1,794 cases from ReDial and 182 from INSPIRED, each with at least six turns of context. Figure~\ref{fig:rq3conv} shows the curves, and Table~\ref{tab:rq3_conv} gives all values.

%% file: contents/layout/long_history_plot.tex
\begin{center}
\centering
\includegraphics[width=\textwidth]{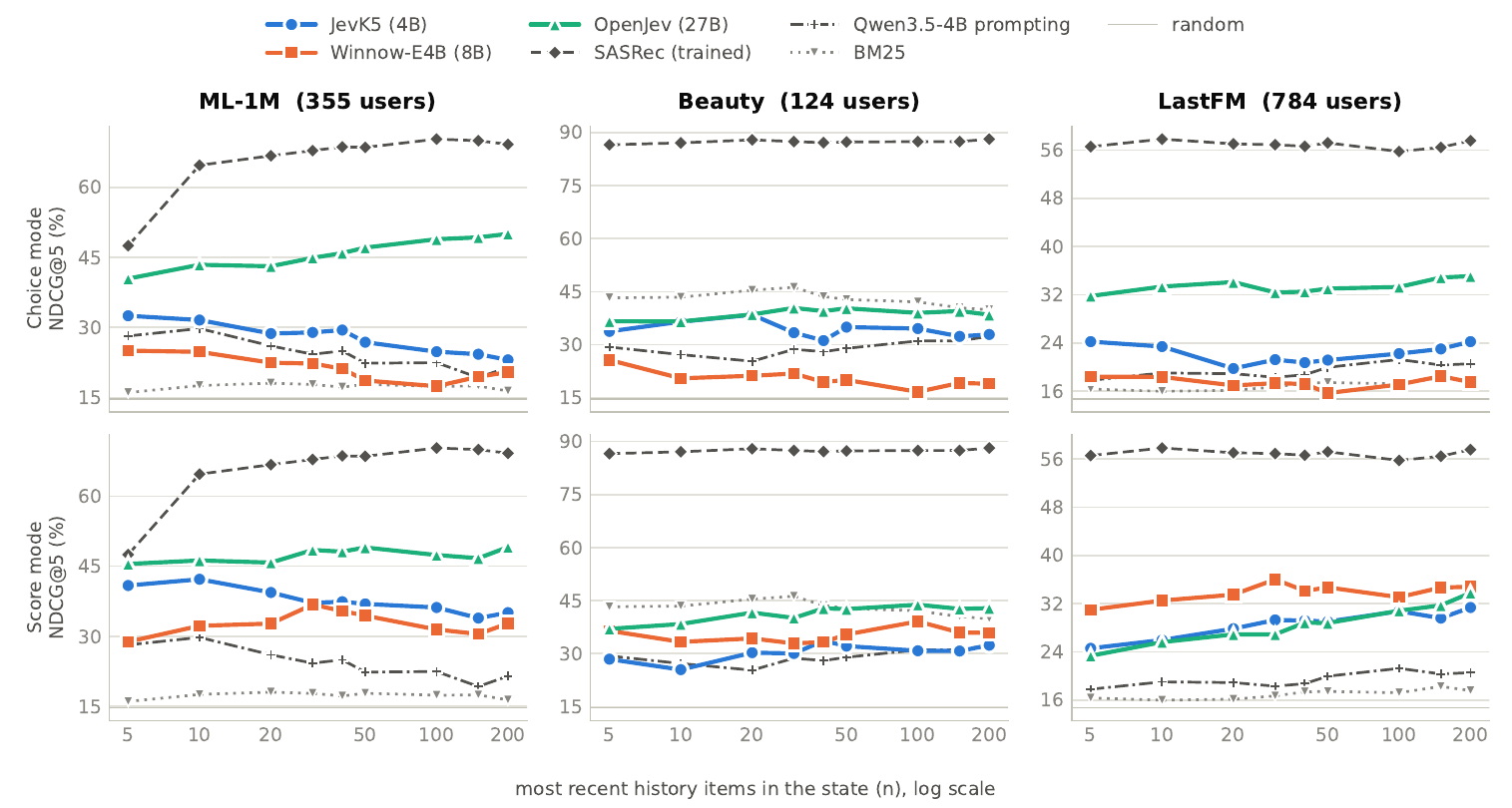}
\captionof{figure}{NDCG@5 against history length up to 200 items on users with at least 200 interactions. The reference SASRec is trained with a 200-item window.}
\label{fig:rq3long}
\end{center}

%% file: contents/layout/history_grid.tex
{\captionsetup{type=table}

\centering
\small
\setlength{\tabcolsep}{3pt}
\begin{tabular}{lllcccccc}
\toprule
Dataset & Model & Mode & $n=5$ & $n=10$ & $n=20$ & $n=30$ & $n=40$ & $n=50$ \\
\midrule
\multirow{9}{*}{ML-1M} & JevK5 & choice & 19.10 / 35.04 & 19.80 / 35.32 & 18.40 / 33.16 & 16.70 / 32.18 & 17.80 / 32.45 & 15.90 / 30.88 \\
 & JevK5 & score & 25.30 / 45.50 & 26.00 / 46.20 & 24.60 / 43.22 & 22.80 / 42.00 & 21.20 / 41.68 & 20.00 / 40.81 \\
 & Winnow-E4B & choice & 13.10 / 27.88 & 11.70 / 26.75 & 9.10 / 25.02 & 8.40 / 24.48 & 7.00 / 23.24 & 6.60 / 21.51 \\
 & Winnow-E4B & score & 15.90 / 32.55 & 19.10 / 35.75 & 17.80 / 36.48 & 22.20 / 39.44 & 22.20 / 39.52 & 22.20 / 39.77 \\
 & OpenJev & choice & 30.30 / 46.82 & 31.20 / 49.22 & 31.60 / 49.89 & 32.90 / 51.76 & 35.70 / 53.76 & 34.80 / 53.85 \\
 & OpenJev & score & 33.40 / 52.85 & 32.60 / 51.72 & 31.90 / 51.88 & 35.30 / 54.10 & 35.90 / 54.22 & 37.40 / 55.65 \\
 & SASRec & -- & 31.20 / 52.54 & 57.90 / 73.99 & 59.40 / 75.42 & 59.60 / 75.49 & 60.50 / 75.90 & 61.20 / 76.24 \\
 & Qwen3.5-4B & prompt & 12.70 / 27.84 & 12.20 / 27.85 & 11.50 / 26.31 & 11.70 / 26.35 & 12.20 / 26.43 & 11.70 / 25.40 \\
 & BM25 & -- & 7.70 / 17.19 & 8.30 / 17.91 & 8.80 / 18.82 & 8.50 / 19.06 & 8.40 / 19.11 & 8.50 / 18.95 \\
\midrule
\multirow{9}{*}{Beauty} & JevK5 & choice & 19.50 / 35.12 & 19.70 / 34.49 & 17.80 / 34.17 & 16.00 / 31.86 & 15.50 / 30.67 & 15.10 / 30.69 \\
 & JevK5 & score & 11.60 / 29.10 & 12.00 / 29.46 & 12.80 / 29.68 & 12.60 / 29.07 & 13.00 / 29.76 & 12.00 / 29.21 \\
 & Winnow-E4B & choice & 12.50 / 28.63 & 9.00 / 23.58 & 8.20 / 22.51 & 8.80 / 23.80 & 9.70 / 23.98 & 8.50 / 22.39 \\
 & Winnow-E4B & score & 19.20 / 35.13 & 19.10 / 37.43 & 17.70 / 36.66 & 18.10 / 36.89 & 16.90 / 37.16 & 19.60 / 38.81 \\
 & OpenJev & choice & 22.00 / 38.90 & 23.80 / 40.90 & 24.60 / 41.35 & 25.00 / 42.15 & 26.00 / 43.24 & 26.50 / 42.95 \\
 & OpenJev & score & 21.30 / 38.49 & 23.80 / 40.85 & 24.60 / 42.70 & 24.90 / 43.04 & 25.50 / 44.28 & 25.60 / 44.04 \\
 & SASRec & -- & 64.50 / 77.66 & 65.90 / 78.76 & 66.40 / 79.36 & 66.00 / 78.96 & 64.50 / 77.97 & 67.10 / 79.80 \\
 & Qwen3.5-4B & prompt & 15.40 / 30.03 & 13.90 / 30.45 & 12.10 / 25.61 & 13.10 / 27.92 & 14.70 / 28.37 & 14.70 / 27.40 \\
 & BM25 & -- & 24.60 / 38.43 & 24.80 / 41.45 & 24.50 / 41.79 & 23.80 / 42.10 & 23.90 / 41.60 & 24.20 / 41.60 \\
\midrule
\multirow{9}{*}{LastFM} & JevK5 & choice & 12.87 / 24.87 & 11.19 / 23.23 & 8.79 / 20.16 & 9.10 / 21.17 & 9.00 / 20.71 & 9.21 / 21.10 \\
 & JevK5 & score & 13.28 / 25.65 & 14.33 / 26.98 & 13.91 / 28.17 & 13.08 / 29.81 & 13.60 / 29.53 & 12.03 / 29.47 \\
 & Winnow-E4B & choice & 8.05 / 19.21 & 7.11 / 18.91 & 5.33 / 17.79 & 4.60 / 17.82 & 4.39 / 17.62 & 4.39 / 16.33 \\
 & Winnow-E4B & score & 17.36 / 32.51 & 17.26 / 33.91 & 19.25 / 34.92 & 20.82 / 36.40 & 19.56 / 35.09 & 20.71 / 35.58 \\
 & OpenJev & choice & 18.10 / 33.40 & 17.99 / 34.40 & 20.71 / 35.45 & 20.19 / 34.81 & 19.87 / 34.78 & 21.03 / 34.89 \\
 & OpenJev & score & 13.39 / 23.55 & 14.23 / 26.41 & 15.06 / 27.65 & 15.06 / 27.40 & 16.74 / 29.29 & 15.69 / 29.01 \\
 & SASRec & -- & 37.13 / 55.85 & 36.92 / 56.76 & 36.92 / 56.90 & 36.51 / 56.85 & 36.19 / 56.46 & 35.88 / 55.90 \\
 & Qwen3.5-4B & prompt & 6.69 / 17.59 & 7.22 / 19.09 & 7.11 / 18.62 & 6.49 / 18.16 & 6.80 / 18.42 & 6.80 / 19.60 \\
 & BM25 & -- & 4.29 / 13.57 & 4.39 / 13.50 & 4.29 / 13.98 & 4.92 / 14.53 & 5.44 / 15.07 & 5.54 / 15.02 \\
\bottomrule
\end{tabular}
\caption{Effect of length: NDCG@1 / NDCG@5 (\%) when the state holds only the $n$ most recent items. Same users, targets and 20 candidates at every length. Decision models in Choice and Score mode, baselines as references.}
\label{tab:rq3}

}

%% file: contents/exhibits/history_length.tex
\includegraphics[width=\textwidth]{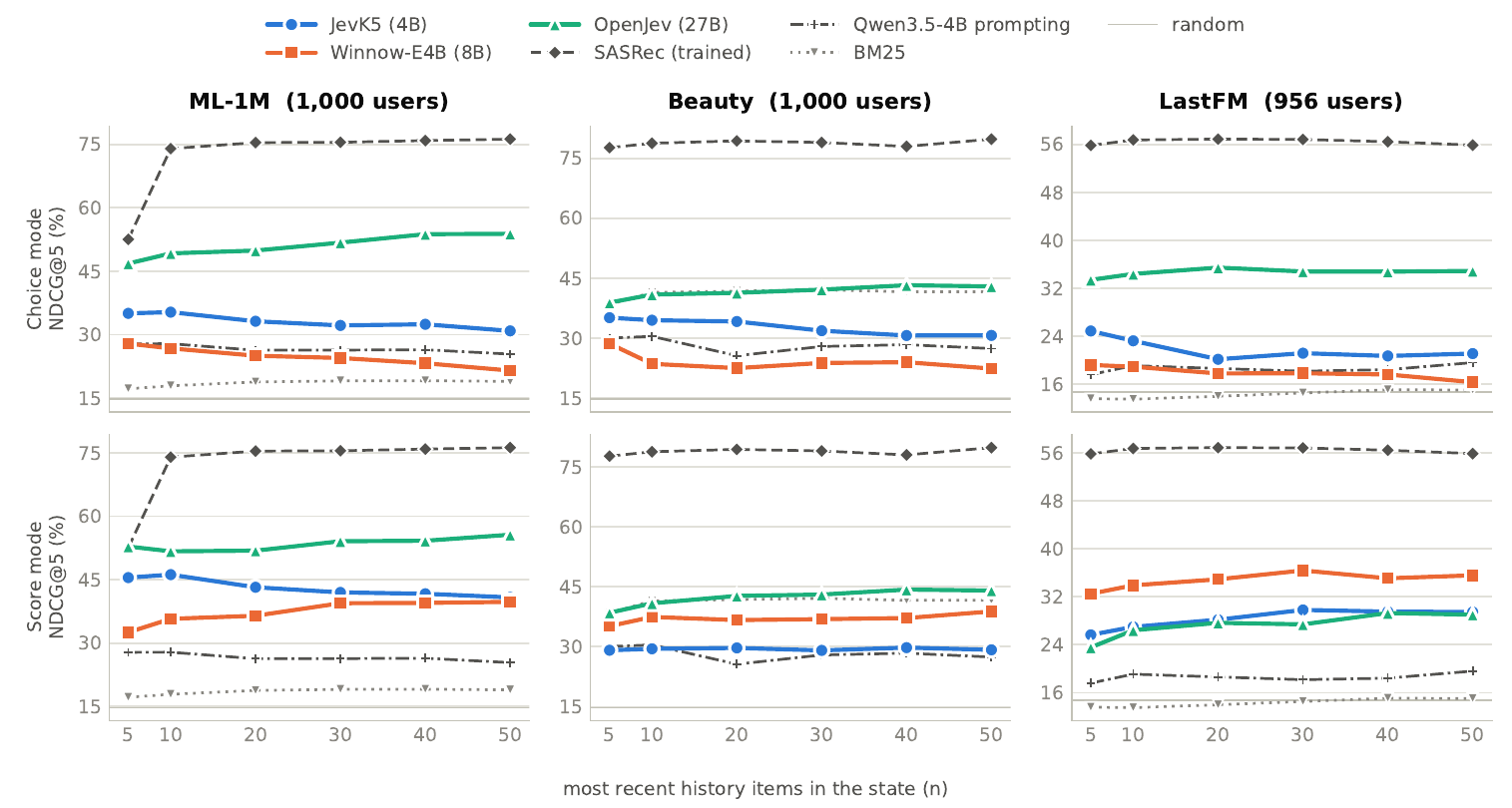}
\caption{NDCG@5 as the number of recent history items increases. Each curve uses the same users, targets, and candidate pools at every length. References include trained SASRec, Qwen3.5-4B prompting, and BM25.}
\label{fig:rq3}

%% file: contents/layout/dialogue_grid.tex
{\captionsetup{type=table}

\centering
\small
\begin{tabular}{lllccccc}
\toprule
Dataset & Model & Mode & $k=1$ & $k=2$ & $k=4$ & $k=6$ & all \\
\midrule
\multirow{8}{*}{ReDial} & JevK5 & choice & 23.69 / 39.30 & 35.34 / 51.49 & 43.31 / 60.34 & 44.65 / 61.81 & 45.37 / 62.60 \\
 & JevK5 & score & 28.21 / 44.87 & 38.35 / 55.51 & 45.76 / 63.56 & 47.88 / 65.40 & 48.22 / 66.30 \\
 & Winnow-E4B & choice & 24.25 / 39.18 & 36.12 / 52.24 & 44.82 / 61.45 & 46.54 / 63.15 & 47.88 / 64.22 \\
 & Winnow-E4B & score & 25.31 / 41.35 & 37.18 / 53.86 & 46.38 / 63.00 & 47.77 / 65.16 & 49.50 / 66.33 \\
 & OpenJev & choice & 31.55 / 49.43 & 45.48 / 62.36 & 53.57 / 70.32 & 56.63 / 72.76 & 56.52 / 72.48 \\
 & OpenJev & score & 32.44 / 49.01 & 44.87 / 61.78 & 52.01 / 68.65 & 53.62 / 69.66 & 54.18 / 70.25 \\
 & Qwen3.5-4B & prompt & 16.05 / 28.65 & 23.36 / 37.89 & 28.21 / 44.75 & 31.44 / 47.78 & 32.16 / 49.04 \\
 & BM25 & -- & 5.41 / 16.04 & 7.19 / 17.81 & 9.31 / 19.68 & 9.36 / 19.69 & 9.25 / 19.60 \\
\midrule
\multirow{8}{*}{INSPIRED} & JevK5 & choice & 19.23 / 34.45 & 34.62 / 50.35 & 38.46 / 56.96 & 36.81 / 55.53 & 38.46 / 57.28 \\
 & JevK5 & score & 19.23 / 36.54 & 31.87 / 49.91 & 33.52 / 54.60 & 37.36 / 56.85 & 35.16 / 57.99 \\
 & Winnow-E4B & choice & 23.08 / 37.04 & 34.07 / 50.22 & 39.56 / 54.41 & 38.46 / 53.63 & 39.56 / 55.86 \\
 & Winnow-E4B & score & 20.88 / 38.22 & 29.12 / 45.84 & 34.62 / 51.65 & 38.46 / 54.65 & 37.91 / 55.57 \\
 & OpenJev & choice & 31.32 / 47.27 & 43.96 / 60.23 & 50.55 / 67.23 & 50.55 / 68.08 & 51.10 / 68.36 \\
 & OpenJev & score & 29.12 / 43.87 & 39.56 / 54.26 & 42.31 / 59.79 & 46.15 / 62.03 & 50.00 / 65.90 \\
 & Qwen3.5-4B & prompt & 13.74 / 26.29 & 19.78 / 36.30 & 22.53 / 41.04 & 25.82 / 44.75 & 24.73 / 42.55 \\
 & BM25 & -- & 8.24 / 15.42 & 10.44 / 18.10 & 12.64 / 20.91 & 12.64 / 21.22 & 10.99 / 20.42 \\
\bottomrule
\end{tabular}
\caption{NDCG@1 / NDCG@5 (\%) when the state holds the $k$ most recent dialogue turns. Same users, targets and 20 candidates at every length. Decision models in Choice and Score mode, baselines as references.}
\label{tab:rq3_conv}

}

%% file: contents/exhibits/dialogue_length.tex
\includegraphics[width=\linewidth]{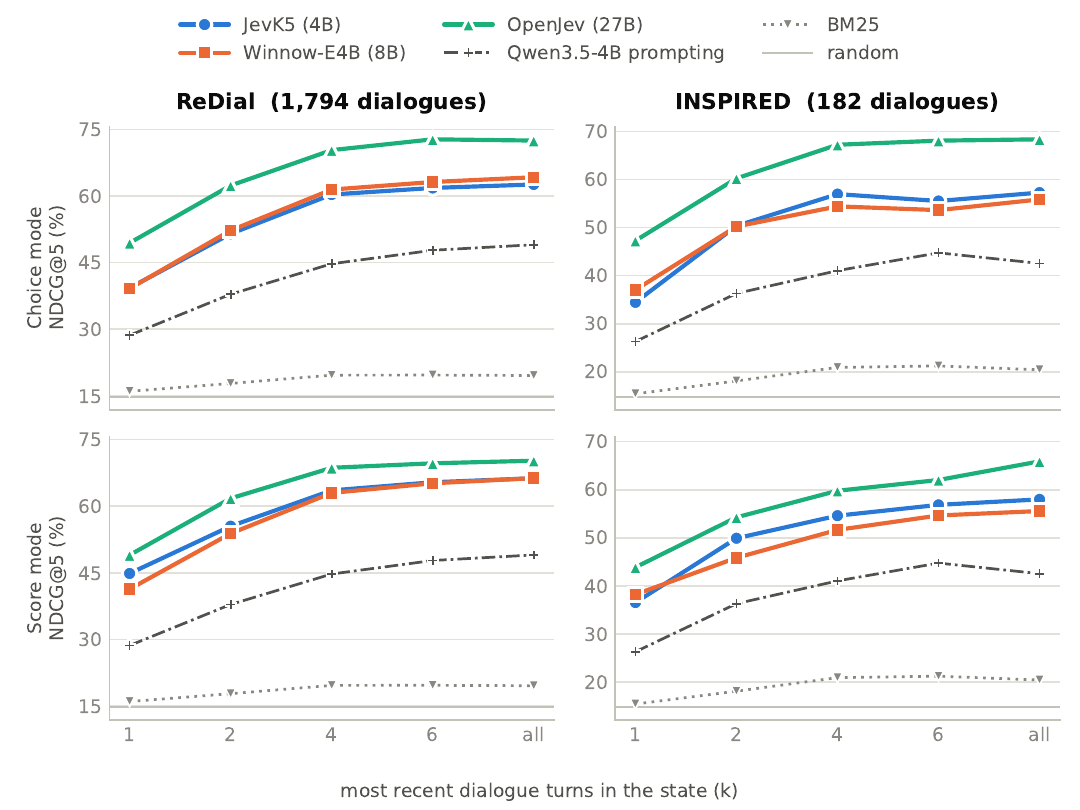}
\caption{NDCG@5 when only the most recent dialogue turns are retained, compared with the full conversation. Each comparison uses the same evaluation instances with at least six turns.}
\label{fig:rq3conv}

%% file: contents/exhibits/movie_mentions.tex
\includegraphics[width=\textwidth]{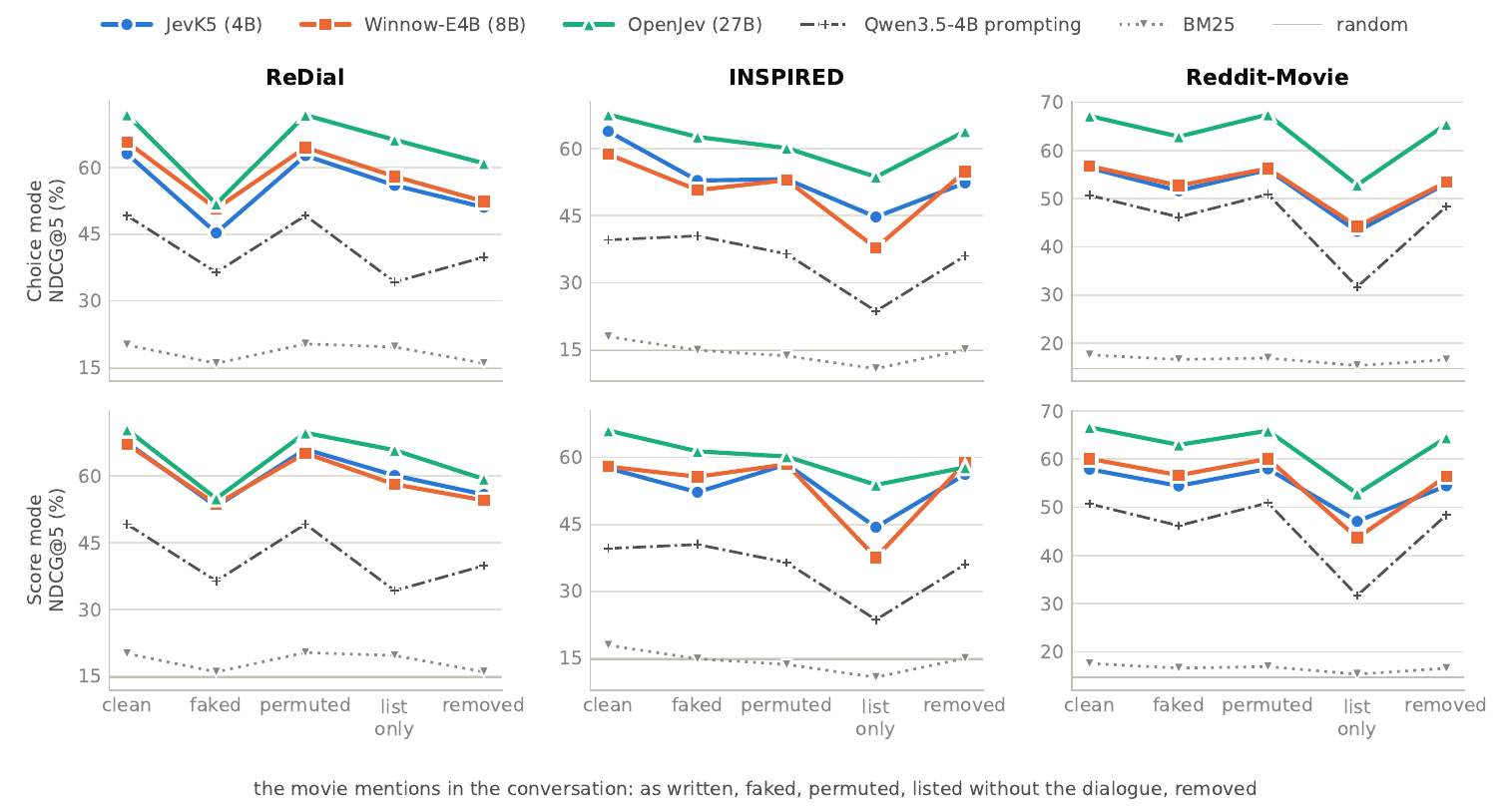}
\caption{NDCG@5 under changes to conversational inputs. Movie mentions are replaced with random titles, swapped among their positions, retained as a list without the surrounding dialogue, or removed. Each condition is compared with the original input on the same evaluation instances.}
\label{fig:rq4conv}

%% file: contents/layout/retriever_setup.tex
\subsubsection{Reranking Retrieved Candidates}\label{sec:reranking}
The experiments so far rank one target among 19 random items. In a deployed system a trained model retrieves a short list first and a reranker reorders it, and the items on that list are all plausible. We take the trained SASRec from Section~\ref{sec:exp_seq}, let it rank the whole catalog minus the user's past, and keep its top 20 as the candidate pool, shuffled. The target is in the pool only when SASRec retrieved it, which happens for 40.1 percent of ML-1M users and 3.5 percent of Beauty users (213 of 6,000), so Beauty is reported but thin. Every ranker then reorders the same pool. A target outside the pool counts as zero, and we also report NDCG@10 on the users whose target was retrieved, which measures reranking alone. \par
We add two ways of combining SASRec with a decision model. Rank fusion sums the reciprocal ranks of the two orders. The confidence gate keeps the decision model's order for the users whose Score margin (Section~\ref{sec:reliability_details}) is above a threshold and SASRec's order otherwise, with the threshold chosen on one half of the users and applied to the other. Table~\ref{tab:rerank} shows the results.